\documentclass[10pt,twocolumn,letterpaper]{article}
\usepackage[pagenumbers]{cvpr}
\usepackage[T1]{fontenc}
\usepackage{amsmath,amssymb,booktabs,multirow,graphicx}
\usepackage{microtype}
\newcommand{\R}{\mathbb{R}}

\newcommand{\A}{\mathcal{A}}

\newcommand{\Lseg}{\mathcal{L}_{\mathrm{seg}}}
\newcommand{\nauc}{\operatorname{nAUC}}
\DeclareMathOperator*{\argmin}{arg\,min}
\DeclareMathOperator*{\argmax}{arg\,max}
\DeclareMathOperator{\Huber}{Huber}

\newcommand{\best}[1]{\textcolor{red}{#1}}
\newcommand{\second}[1]{\textcolor{blue}{#1}}

\definecolor{cvprblue}{rgb}{0.21,0.49,0.74}
\usepackage[breaklinks,colorlinks,allcolors=cvprblue]{hyperref}
\usepackage[capitalize]{cleveref}
\crefname{appendix}{Sec.}{Secs.}
\Crefname{appendix}{Sec.}{Secs.}
\ifdefined\pdfminorversion
\fi
\title{AdaHSS: Learning What to Measure for Hyperspectral Segmentation}
\author{%
  Ziqing Zhao\textsuperscript{1,2}\qquad
  Ming-Fei Li\textsuperscript{1}\qquad
  Ling-An Wu\textsuperscript{2}\\[4pt]
  \normalsize\textsuperscript{1}Institute of Physics, Chinese Academy of Sciences, China\\
  \normalsize\textsuperscript{2}University of the Chinese Academy of Sciences, China%
}
\hypersetup{
  pdftitle={AdaHSS: Learning What to Measure for Hyperspectral Segmentation},
  pdfauthor={Ziqing Zhao, Ming-Fei Li, Ling-An Wu}
}
\begin{document}
\maketitle
\begin{abstract}
  Hyperspectral imaging (HSI) records material differences that RGB cameras miss and improves downstream tasks such as camouflaged and salient object segmentation.
However, this benefit comes with a high time cost due to 
HSI acquisition.
We ask how much of this improvement can be harvested with a few scene-selected spectral measurements.
To address this question, we introduce AdaHSS, an adaptive hyperspectral segmentation
method that learns to
actively select the next band to acquire for a given scene, starting from an RGB preview.
It reduces the acquisition cost while retaining most of the segmentation gain of dense HSI input.
AdaHSS consists of a predictor and a policy.
The former encodes each spectral image together with its residual from a per-scene RGB
fit and injects the resulting spectral evidence into a frozen RGB segmentation model.
The latter reads the RGB image, the acquired images and the current prediction, and
then selects the next measurement action.
The predictor raises intersection over union (IoU) from 60.56\% with RGB to 68.75\% with all bands
and retains 93.5\% of the full-spectrum gain with 16 random bands.
Over budgets from 0 to 16 captures, the policy improves Structure-measure (S-measure)
area and IoU-area by 0.65 and 0.76 points over uniform sampling and by 0.32 and 0.47
points over the best scene-independent band order.
With 61 simulated Gaussian filters modeled on liquid-crystal tunable filters, the policy
improves IoU by 2.59 points over uniform settings at two captures.
These results show that task-directed spectral acquisition obtains much of the
segmentation benefit of dense hyperspectral input from sparse measurements.

\end{abstract}
\section{Introduction}
\label{sec:introduction}

Hyperspectral imaging samples the reflected spectrum at hundreds of wavelengths and can
therefore separate materials that look alike in RGB, which benefits remote sensing,
medical imaging and
surveillance~\citep{bioucas2013hyperspectral,lu2014medical,shimoni2019military}. Recent
benchmarks use hyperspectral imaging for salient and camouflaged object
segmentation~\citep{qiu2025hsod,bai2026hypercod}. Camouflaged objects are hard to find
precisely because their color and texture match the background~\citep{fan2020camouflaged}.

The advantage over RGB is real but uneven. RGB models built on large pretrained backbones
are strong~\citep{kirillov2023sam,xiong2025sam3unet}. In our reproduction
(\cref{tab:prediction}), SAM3-UNet outperforms all hyperspectral-only baselines.
Adding all 200 bands to SAM3-UNet with our predictor (\cref{sec:predictor}) raises
intersection over union (IoU) by
8.19 points on HyperCOD, but by only 0.85 on HSOD-BIT-V2.

Meanwhile, the cost of this margin is high. A HyperCOD cube of $1240\times1680$ pixels
and 200 bands has about 66.7 times the data volume of its RGB image at the same spatial
resolution and bit depth.
Push-broom cameras acquire such a cube by
scanning a line across the scene, while tunable-filter cameras take one capture per band,
and computational snapshot cameras sacrifice spatial resolution and solve an
inverse problem~\citep{hagen2013snapshot,gat2000tunable,wagadarikar2008cassi}.
A full cube for a few IoU points is hard to justify outside the laboratory, especially in
ground-based applications where time and cost are critical.

We therefore ask how to pay a minimal acquisition cost for most of this margin.
We aim at detecting and reducing redundancy in hyperspectral acquisition. For example,
neighboring bands are strongly correlated, so a few characteristic bands may carry most of the
task-relevant information. The characteristic bands, however, depend on the scene and
the material properties of the object and its surroundings. Therefore, acquisition should
adapt to each scene.

To give cost a concrete meaning, we adopt a hypothetical but realizable device: an RGB
camera co-registered with a monochrome camera behind an electronically tunable narrowband
filter, such as a liquid-crystal tunable filter (LCTF)~\citep{gat2000tunable}. The RGB
image is always available, and each filter setting yields one spectral image for one
capture. Spectral images thus supplement RGB rather than replace it, and the budget is
the number of captures.

\begin{figure*}[t]
  \centering
  \includegraphics[width=\textwidth]{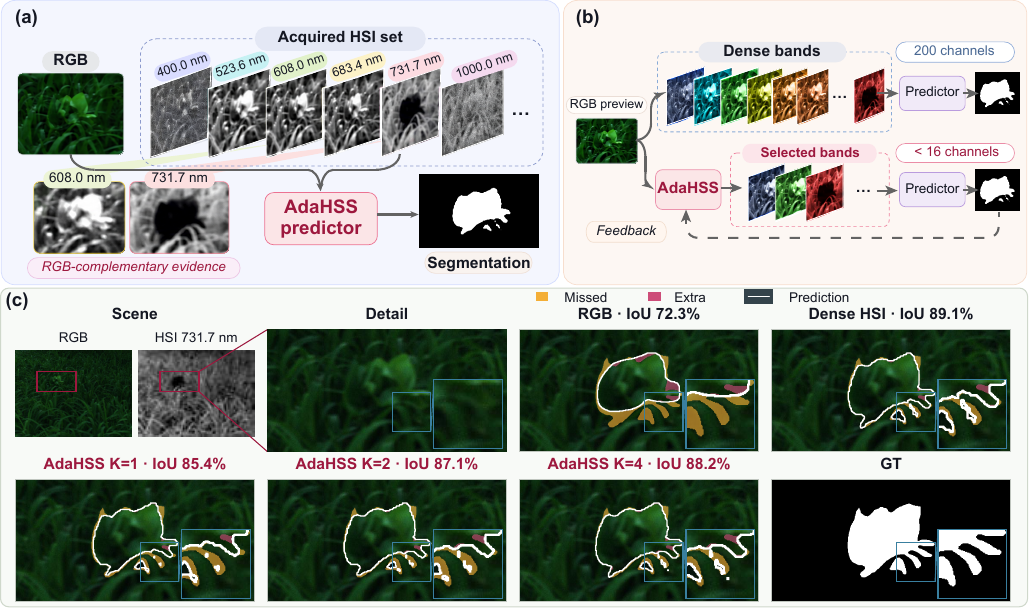}
  \caption{\textbf{AdaHSS acquires spectral evidence for segmentation.} (a) RGB supplies
    spatial structure, while hyperspectral images expose hidden object evidence. (b) AdaHSS works
    with the predictor to actively acquire spectral bands starting from an RGB preview. (c)
    On HyperCOD test scene 32, segmentation results for one, two and four acquired bands
    against RGB and all 200
  bands. The 731.7\,nm image shows the foreground--background contrast. GT: ground truth.}
  \label{fig:hero}
\end{figure*}

AdaHSS (adaptive hyperspectral segmentation) operates this device in a closed loop
(\cref{fig:hero}). A predictor fuses the RGB image and any set of acquired spectral
images into a segmentation map, while a policy inspects the RGB image, the acquired images and
the current map, then selects the next filter setting. On HyperCOD, 16 random bands
already retain 93.5\% of the IoU gain of all 200 bands, and with only two of the 200
captures the policy reaches 66.91 IoU, against 64.87 with uniform sampling and 65.67 with
the best scene-independent band order.

Because the measurement model describes each setting by its spectral response rather than
a band index, the formulation extends beyond ideal single-band filters, which we show with
61 LCTF-like Gaussian responses.

Our contributions are:
\begin{itemize}
  \item \textbf{Problem.} We formulate budgeted, RGB-complemented spectral acquisition
    for segmentation, where each action selects a filter setting for one capture.
    We evaluate the quality--cost curve over budgets from 0 to 16 captures.
  \item \textbf{Predictor.} An RGB-complementary set predictor encodes each acquired
    image together with its residual from a per-scene RGB fit and pools an arbitrary-sized
    set of images into a spectral prompt for a frozen RGB segmenter. With 165K trainable
    parameters, it
    exceeds all eight reproduced RGB and hyperspectral baselines in IoU and S-measure on
    both benchmarks, raising HyperCOD IoU from 60.56\% to 68.75\%.
  \item \textbf{Policy.} A feedback acquisition policy, trained by myopic one-step
    quality-gain regression, outperforms uniform, farthest-point, population-greedy, DIME and SEFA
    acquisition on HyperCOD in S-area and IoU-area. Further
    experiments with Gaussian responses show a 2.59-point IoU improvement over uniform
    settings at two captures.
\end{itemize}

\section{Related Work}
\label{sec:related}

\paragraph{Hyperspectral and RGB foreground segmentation.}
In camouflaged or salient object detection, objects that blend into or stand out
from their surroundings are segmented~\citep{fan2020camouflaged,fan2022concealed,borji2019salient}.
Strong RGB models aggregate multiscale features or adapt segmentation foundation
models~\citep{liu2019poolnet,pang2024zoomnext,zheng2024birefnet,kirillov2023sam,ravi2025sam2,xiong2025sam3unet}.
HSOD-BIT-V2 and HyperCOD add 200-band cubes to salient and camouflaged
scenes~\citep{qiu2025hsod,bai2026hypercod}, following earlier hyperspectral saliency
datasets~\citep{imamoglu2018hssod,liu2025dssn}, and hyperspectral models learn
spectral--spatial representations from the dense
cube~\citep{wang2025hypersigma,hurtado2026adapter,liu2024dstc}. Instead, AdaHSS adds an
acquired spectral set of any size to an RGB model.

\paragraph{Spectral acquisition, band selection and recovery.}
Push-broom, tunable-filter and snapshot imagers trade acquisition time, light efficiency
and spatial resolution~\citep{hagen2013snapshot,gat2000tunable,lapray2014msfa}. Coded
snapshot systems recover the cube
computationally~\citep{wagadarikar2008cassi,yuan2021sci}, and learned designs optimize
sensor multiplexing patterns~\citep{chakrabarti2016learning} or filter
responses~\citep{nie2018deeply} jointly with reconstruction. Band selection chooses a
fixed band subset from an acquired
cube~\citep{chang1999joint,wang2018optimal,cai2020bsnets}, possibly for a downstream
task~\citep{blumberg2024tadred}, and RGB-to-spectrum recovery infers the cube from
RGB~\citep{arad2016sparse,cai2022mst,finlayson2025matrixr}. These methods need the full
cube, fix the design in advance, or aim at reconstruction, whereas AdaHSS chooses measurements
per scene before acquiring them and uses them directly for segmentation.

\paragraph{Active feature acquisition and active sensing.}
Active feature acquisition chooses which feature of an instance to observe next based on
those already observed, using reinforcement learning~\citep{shim2018joint}, generative
models of missing features~\citep{ma2019eddi,li2021active}, or
conditional-mutual-information objectives~\citep{covert2023learning,gadgil2024dime}, while SEFA
reasons over stochastic latent encodings~\citep{norcliffe2025sefa}. Active magnetic
resonance imaging (MRI) selects
$k$-space lines for each scan~\citep{zhang2019reducing,pineda2020active}, whereas LOUPE
learns one sampling pattern jointly with reconstruction~\citep{bahadir2020deep}.
Because seemingly adaptive policies can converge to fixed patterns~\citep{bakker2022adaptive},
we compare against fixed and population-greedy orders and a policy without access to
acquired images. Our predictor builds on set
functions~\citep{zaheer2017deepsets,lee2019set} and our policy on latent-token
attention~\citep{jaegle2022perceiverio}.

\section{Methods}
\label{sec:method}

\begin{figure*}[t]
  \centering
  \includegraphics[width=\textwidth]{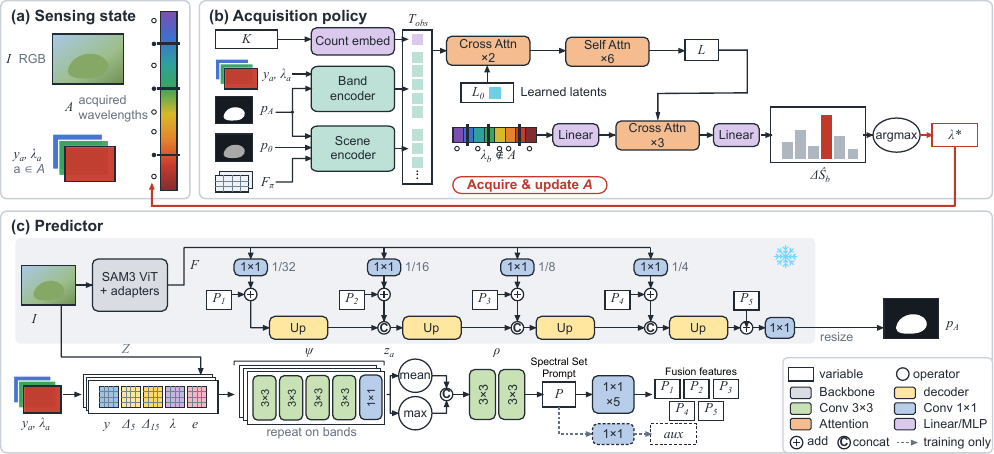}
  \caption{\textbf{AdaHSS predictor and acquisition policy.} (a) Sensing state: RGB and
    acquired spectral images. (b) The policy selects the highest-gain band from wavelength
    queries and state tokens. (c) The predictor encodes each acquired image, wavelength
    and RGB-fit residual. Mean/max pooling forms a spectral set prompt injected into
    five stages of the frozen RGB decoder.
  MLP: multilayer perceptron.}
  \label{fig:method}
\end{figure*}

\subsection{Sensing model and objective}
\label{sec:measurement}
\paragraph{Measurement model.} Let $\Omega$ be the pixel grid and $X(p,\ell)$ the scene
radiance at pixel $p\in\Omega$ and wavelength $\lambda_{\ell}$, $\ell=1,\ldots,L$. Setting
$a$ has transmission $r_{a}(\lambda)$ and records
\begin{equation}
  y_{a}(p)=\sum_{\ell=1}^{L}r_{a}(\lambda_{\ell})\,X(p,\ell)\,\Delta\lambda_{\ell}+\epsilon_{a}(p),
  \label{eq:measurement}
\end{equation}
where $\Delta\lambda_{\ell}$ is the spectral sampling width and $\epsilon_{a}$ is noise.
The modeled device pairs an RGB camera, whose image $I$ is free, with a monochrome
camera behind a tunable filter with a finite set of settings $\mathcal U$. Each setting
$a\in\mathcal U$ yields one co-registered image $y_{a}$ per capture, is acquired at most
once, and the budget is the number of captures. In the idealized \emph{narrowband} setup,
$\mathcal U$ has $L=200$ settings and $y_{a}(p)=X(p,a)$ up to a constant, whereas the
\emph{Gaussian} setup (\cref{sec:encoder}) has 61 broader responses closer to real
filters. A simulator computes $y_{a}$ from the stored cube. Beyond $I$, the predictor and
policy receive only acquired images and the center wavelength $\lambda_{a}$ of each setting.

\paragraph{Acquisition loop.}
Let $\A_{t}\subseteq\mathcal U$ be the set of settings acquired after $t$ captures, with
$\A_{0}=\varnothing$, and $\mathcal O_{t}=\{(y_{a},\lambda_{a}):a\in\A_{t}\}$ the corresponding
observations. A predictor $F_{\theta}$ outputs a foreground probability map $\hat M_{t}=\hat
M_{\A_{t}}=F_{\theta}(I,\mathcal O_{t})\in[0,1]^{\Omega}$, thresholded at 0.5 when a binary
mask is needed. The ground-truth mask is $M\in\{0,1\}^{\Omega}$. A policy chooses the
next setting $a_{t}\notin\A_{t}$ from the visible state, and $\A_{t+1}=\A_{t}\cup\{a_{t}\}$, so
the acquired sets are nested (\cref{fig:method}(a)).

\paragraph{Objective: quality over the whole budget range.}
The useful budget is often unknown when acquisition begins, so we score the whole
quality--budget curve. Let
$q\in[0,100]$ be a segmentation quality, either Structure-measure
(S-measure)~\citep{fan2017structure} of
$\hat M$ or IoU of the thresholded mask, and let $q_{i}(k)$ be the quality on scene $i$
after $k$ captures. With maximum budget $B$, we define the normalized area under the curve (nAUC):
\begin{equation}
  \nauc_{q,B}(i)=\frac{1}{B}\Big[\tfrac12q_{i}(0)+\sum_{k=1}^{B-1}q_{i}(k)+\tfrac12q_{i}(B)\Big].
  \label{eq:nauc}
\end{equation}
This trapezoidal area uses linear interpolation between integer budgets and has the
units of $q$. It rewards high quality with few captures. We use $B=16$ and call
$\nauc_{S,16}$ and $\nauc_{\mathrm{IoU},16}$
\emph{S-area} and \emph{IoU-area}. The policy should maximize their scene means. Static
rules that build a separate set per budget are scored by the same formula.

\subsection{RGB-complementary spectral set predictor}
\label{sec:predictor}
The AdaHSS predictor $F_{\theta}$ (\cref{fig:method}(c)) consists of a frozen RGB foundation
segmentation model $F_{0}$, here
SAM3-UNet~\citep{xiong2025sam3unet}, and a trainable spectral branch that turns $\mathcal
O_{t}$ into a spatial prompt for the decoder of $F_{0}$. With no acquisition, the branch is
bypassed and $\hat M_{0}=F_{0}(I)$. The model works on a resized canvas whose image pixels
form $\Omega'$, and predictions are resized to the original size for evaluation.

\paragraph{Per-scene RGB residual.}
To isolate what a spectral image adds to RGB, let $N=|\Omega'|$, vectorize
$y_{a}\in\R^{N}$, and stack the RGB values into the design matrix $Z_{I}\in\R^{N\times4}$
with rows $[R(p),G(p),B(p),1]$. The
least-squares fit and residual are
\begin{equation}
  \hat\beta_{a}=\argmin_{\beta\in\R^4}\|y_{a}-Z_{I}\beta\|_{2}^2,
  \qquad e_{a}=y_{a}-Z_{I}\hat\beta_{a}.
  \label{eq:residual}
\end{equation}
$Z_{I}\hat\beta_{a}$ is the best per-scene linear prediction of $y_{a}$ from RGB, so the
residual $e_{a}$ highlights materials whose response at $\lambda_{a}$ is not predictable from
their color. Because the fit is linear, the residual of a filtered image is the filtered
combination of per-band residuals (Supp.\ Sec.~E).

\paragraph{Shared measurement encoder.}
Each acquired image becomes a five-channel input on the prompt grid of size $H'\times
W'$:
\begin{equation}
  u_{a}=\big[y_{a},\;y_{a}-\operatorname{AP}_{5}(y_{a}),\;
    y_{a}-\operatorname{AP}_{15}(y_{a}),\;
  \bar\lambda_{a}\mathbf1,\;e_{a}\big],
  \label{eq:channels}
\end{equation}
where $\operatorname{AP}_{r}$ is an $r\times r$ box average with replicated borders.
The second and third channels are local contrasts, $\mathbf1$ is the all-ones image, and
$\bar\lambda_{a}=(\lambda_{a}-400\,\mathrm{nm})/(600\,\mathrm{nm})$ encodes the center
wavelength. A shared dilated convolutional neural network (CNN) $\psi_{\theta}$ maps
$u_{a}$ to features
$z_{a}=\psi_{\theta}(u_{a})\in\R^{32\times H'\times W'}$ (layers in Supp.\ Sec.~A).

\paragraph{Set fusion.}
For $|\A|>0$, the branch pools the features of all acquired images at every location:
\begin{equation}
  h_{\A}=\rho_{\theta}\!\Big(\Big[
      \tfrac{1}{|\A|}\textstyle\sum_{a\in\A}z_{a},\;
  \max_{a\in\A}z_{a}\Big]\Big)\in\R^{32\times H'\times W'},
  \label{eq:pool}
\end{equation}
where the maximum is elementwise, $[\cdot,\cdot]$ concatenates channels, and
$\rho_{\theta}$ is a small convolutional block. $h_{\A}$ is independent of acquisition
order, needs no zero-filled channels for missing settings, and is updated from a
running sum and maximum. A separate $1\times1$ projection adds the resized $h_{\A}$ to
each of the five decoder stages of $F_{0}$.

\paragraph{Predictor training.}
One predictor serves all budgets: each sample draws an empty set or $K$ random bands,
mostly with $K\le16$ (Supp.\ Sec.~B). With $\Lseg$ the boundary-weighted binary
cross entropy plus soft-IoU loss of F$^3$Net~\citep{wei2020f3net} over $\Omega'$,
training minimizes $\Lseg(\hat M_{\A},M)+0.4\,\Lseg(\hat M^{\mathrm{aux}}_{\A},M)$, where
a $1\times1$ auxiliary head on $h_{\A}$, discarded at inference, predicts the
spectral-only map $\hat M^{\mathrm{aux}}_{\A}$.

\subsection{Scene-conditioned acquisition policy}
\label{sec:policy}
\paragraph{Visible state.}
At step $t$ the policy sees $s_{t}=(I,\hat M_{0},\hat M_{t},\mathcal O_{t},t)$: the RGB image,
the RGB-only and current probability maps, the acquired images with their wavelengths,
and the number of acquisitions (\cref{fig:method}(b)). It never sees unacquired images or
the ground truth. It
is tokenized into a memory: \emph{scene tokens} combine frozen SAM3 image-encoder
features of $I$ with a convolutional encoding of $[\hat M_{0},\hat M_{t}]$. Each acquired
image, stacked with $\hat M_{t}$ and $y_{a}\odot\hat M_{t}$, is encoded by a small CNN and
pooled on a coarse spatial grid into \emph{evidence tokens} with cell and wavelength
embeddings, and a \emph{count token} encodes $t$ (sizes in Supp.\ Sec.~A).

\paragraph{Candidate scoring.}
Following Perceiver IO~\citep{jaegle2022perceiverio}, learned latent tokens read the
memory through cross-attention and are refined by self-attention. Each unacquired
setting $a$ forms a query from a sinusoidal code of $\lambda_{a}$ and its distance
$d(a,\A_{t})=\min_{b\in\A_{t}}|\lambda_{a}-\lambda_{b}|/(600\,\mathrm{nm})$ to the nearest acquired
wavelength ($d=1$ if $\A_{t}=\varnothing$). Cross-attention blocks let each query
attend to the latent and scene tokens, and a linear layer outputs the predicted gain
$g_{\phi}(s_{t},a)$ in S-measure points, where $\phi$ denotes all policy parameters. The
policy acts greedily:
\begin{equation}
  a_{t}=\argmax_{a\in\mathcal U\setminus\A_{t}}g_{\phi}(s_{t},a),\qquad
  \A_{t+1}=\A_{t}\cup\{a_{t}\},
  \label{eq:action}
\end{equation}
after which $y_{a_{t}}$ is acquired, $\hat M_{t+1}$ is computed, and the state is rebuilt.

\paragraph{Offline gain labels.}
We construct offline supervision for one-step S-measure gains in four steps.
(i)~\emph{Teacher.} Label generation and deployment use the final frozen predictor
$F_{\theta}$, trained on all training scenes.
(ii)~\emph{States.} For each training scene, we generate four random acquisition
trajectories and save 90 state records at selected steps. At step $k$, the acquired
set contains $k$ settings whose measurements, together with the scene's RGB and
prediction maps, define a state. We save states up to $k=32$, with most at $k\le16$,
the budget range covered by S-area (sampling schedule in Supp.\ Sec.~B).
Let $s_j$ denote a saved state and $\A_j$ its acquired set.
(iii)~\emph{Candidates.} For each state, we randomly sample up to 49 unacquired
settings as $\mathcal C_j\subseteq\mathcal U\setminus\A_j$.
(iv)~\emph{Labels.} Each candidate $a\in\mathcal C_j$ is evaluated separately from
the same acquired set $\A_j$, giving the one-step gain
\begin{equation}
  \Delta_{j}(a)=100\big[q_{S}(\hat M_{\A_{j}\cup\{a\}},M_{i(j)})-q_{S}(\hat
  M_{\A_{j}},M_{i(j)})\big],
  \label{eq:gain}
\end{equation}
where $i(j)$ identifies the training scene, $M_{i(j)}$ is its ground-truth mask,
$q_S\in[0,1]$ is S-measure at model resolution, and $\hat M_{\A}$ is the teacher's
prediction from set $\A$. The policy is fitted by minimizing
\begin{equation}
  \mathcal L_{\mathrm{policy}}=\frac{1}{n_{\mathcal J}}\sum_{j\in\mathcal
  J}\sum_{a\in\mathcal C_{j}}\Huber_{1}\!\big(g_{\phi}(s_{j},a)-\Delta_{j}(a)\big),
  \label{eq:policy_loss}
\end{equation}
where each minibatch $\mathcal J$ contains state records drawn uniformly from the bank,
$n_{\mathcal J}=\sum_{j\in\mathcal J}|\mathcal C_{j}|$, and $\Huber_{1}(u)$ equals $u^2/2$
for $|u|\le1$ and $|u|-1/2$ otherwise.
Training samples individual states from the random trajectories and optimizes one-step
gains. Evaluation follows the greedy acquisition rule~\cref{eq:action} from
$\A_{0}=\varnothing$ and scores complete trajectories by S-area and
IoU-area (\cref{eq:nauc}) at the original resolution.

\paragraph{RGB-anchor control.}
The first choice $b(I)=a_{0}$ depends on the scene but not on spectral feedback. To
measure this scene conditioning alone, the \emph{RGB anchor} rule takes, for each budget
$K$, the $K$ evenly spaced settings from the first to the last (the first alone for
$K=1$) and replaces the one closest in wavelength to $\lambda_{b(I)}$ by $b(I)$.
No acquired image influences these per-budget sets.

\subsection{Tunable-filter setup}
\label{sec:encoder}
A liquid-crystal tunable filter electronically selects a bell-shaped passband roughly
10\,nm wide~\citep{gat2000tunable}. We model it with 61 Gaussian settings centered at
$\mu_{a}=400+10a$\,nm, $a=0,\ldots,60$, with 10\,nm full width at half maximum (FWHM):
\begin{equation}
  r_{a}(\lambda)=\exp\!\Big[-4\ln2\,\Big(\frac{\lambda-\mu_{a}}{10\,\mathrm{nm}}\Big)^2\Big].
  \label{eq:gaussian}
\end{equation}
Images are simulated from the 200 bands by \cref{eq:measurement} without noise and with
one intensity scale for all settings, preserving their throughput differences. The
predictor and policy identify each setting by $\lambda_{a}=\mu_{a}$ and are retrained on the
simulated images.

\section{Experiments}
\label{sec:experiments}

\begin{table*}[t]
  \centering
  \caption{\textbf{Segmentation results.} Performance of different segmentation methods
    on HyperCOD and HSOD-BIT-V2 datasets. S, $E_{\mathrm{mean}}$, IoU, and adaptive F are
    points ($\times100$), whereas MAE is unscaled. For AdaHSS, each acquired band adds 35.9
    GFLOPs to the 883.4 of
    SAM3-UNet. $\uparrow$/$\downarrow$: higher/lower is better.
  \best{red}: best, \second{blue}: second best.}
  \label{tab:prediction}
  \setlength{\tabcolsep}{2.4pt}
  \footnotesize
  \begin{tabular}{llrrrrrrrrrrrr}
    \toprule
                                           &         &            &        & \multicolumn{5}{c}{HyperCOD (280 train / 70 test)} & \multicolumn{5}{c}{HSOD-BIT-V2 (400 train / 100 test)} \\
    \cmidrule(lr){5-9}\cmidrule(lr){10-14}
    Method                                 & Input   & Params (M) & GFLOPs & S$\uparrow$                                        & $E_{\mathrm{mean}}$$\uparrow$ & IoU$\uparrow$   & MAE$\downarrow$  & Adp-F$\uparrow$ & S$\uparrow$     & $E_{\mathrm{mean}}$$\uparrow$ & IoU$\uparrow$   & MAE$\downarrow$  & Adp-F$\uparrow$ \\
    \midrule
    PoolNet~\citep{liu2019poolnet}         & RGB     & 68.3       & 227.4  & 71.901                                             & 73.032                        & 38.956          & 0.00333          & 49.725          & 82.902          & 86.410                        & 64.766          & 0.02278          & 71.740 \\
    ZoomNeXt~\citep{pang2024zoomnext}      & RGB     & 28.2       & 173.1  & 82.036                                             & 84.622                        & 60.095          & \second{0.00206} & 56.770          & 88.413          & 89.890                        & 74.238          & 0.01372          & 69.960 \\
    BiRefNet~\citep{zheng2024birefnet}     & RGB     & 220.2      & 396.9  & 80.687                                             & 87.038                        & 56.337          & 0.00218          & \second{65.221} & 89.510          & 91.886                        & 76.353          & 0.01070          & 79.307 \\
    SAM3-UNet~\citep{xiong2025sam3unet}    & RGB     & 449.0      & 883.4  & \second{83.472}                                    & \second{92.905}               & \second{60.555} & 0.00228          & 62.943          & \second{91.117} & \second{95.127}               & \second{79.428} & \second{0.01002} & \best{80.137} \\
    \midrule
    DSSN~\citep{liu2025dssn}               & HSI     & 5.6        & 46.9   & 76.127                                             & 77.882                        & 47.760          & 0.00307          & 55.466          & 81.828          & 86.005                        & 63.015          & 0.02707          & 71.071 \\
    HSI-Adapter~\citep{hurtado2026adapter} & HSI     & 162.8      & 625.4  & 80.305                                             & 80.150                        & 53.290          & 0.00237          & 59.096          & 85.553          & 86.613                        & 69.301          & 0.01413          & 70.538 \\
    HyperSIGMA ~\citep{wang2025hypersigma} & HSI     & 309.3      & 711.4  & 74.150                                             & 75.513                        & 41.252          & 0.00386          & 37.773          & 76.344          & 75.377                        & 50.878          & 0.03157          & 53.664 \\
    DSTC ~\citep{liu2024dstc}              & HSI     & 33.5       & 78.3   & 71.084                                             & 61.378                        & 32.447          & 0.00406          & 33.660          & 69.584          & 63.296                        & 37.691          & 0.04649          & 47.533 \\
    \midrule
    AdaHSS                                 & RGB+HSI & 449.2      & 8071.8 & \best{87.570}                                      & \best{93.560}                 & \best{68.745}   & \best{0.00161}   & \best{66.680}   & \best{91.426}   & \best{95.170}                 & \best{80.279}   & \best{0.00994}   & \second{80.014} \\
    \bottomrule
  \end{tabular}
\end{table*}

\subsection{Setup}
\paragraph{Datasets and baselines.}
HyperCOD has 350 camouflaged-object scenes with an official 280/70 training/test
split~\citep{bai2026hypercod}. For the 500 salient-object scenes of HSOD-BIT-V2 we use a
fixed 400/100 split stratified by foreground area~\citep{qiu2025hsod}.
We reproduce four RGB and four hyperspectral models (\cref{tab:prediction}) on the same splits.

\paragraph{Training.}
All predictors train for 150 epochs and AdaHSS policies for 64,000 updates on the full training
set with AdamW~\citep{loshchilov2019adamw} and seed 2026 (recipe in Supp.\ Sec.~B).
Architectures and training lengths were developed on a 240/40 split of the HyperCOD
training scenes and then frozen; the final checkpoint of each model is evaluated.
Images are resized to $336\times455$ image pixels and form $\Omega'$. Then they
are padded to the nearest supported canvas size for each method. Metrics are calculated
on the original ground-truth resolution.

\paragraph{Metrics.}
We report S-measure~\citep{fan2017structure}, mean enhanced alignment
$E_{\mathrm{mean}}$~\citep{fan2018enhanced}, IoU at threshold 0.5 and adaptive
F-measure~\citep{achanta2009frequency} in points and unscaled mean absolute error
(MAE), plus
S-area, IoU-area (\cref{eq:nauc}) and IoU with $K$ bands (IoU@$K$).

\subsection{Spectral benefit and sparse sufficiency}
\label{sec:prediction_results}
\begin{figure*}[t]
  \centering
  \includegraphics[width=\textwidth]{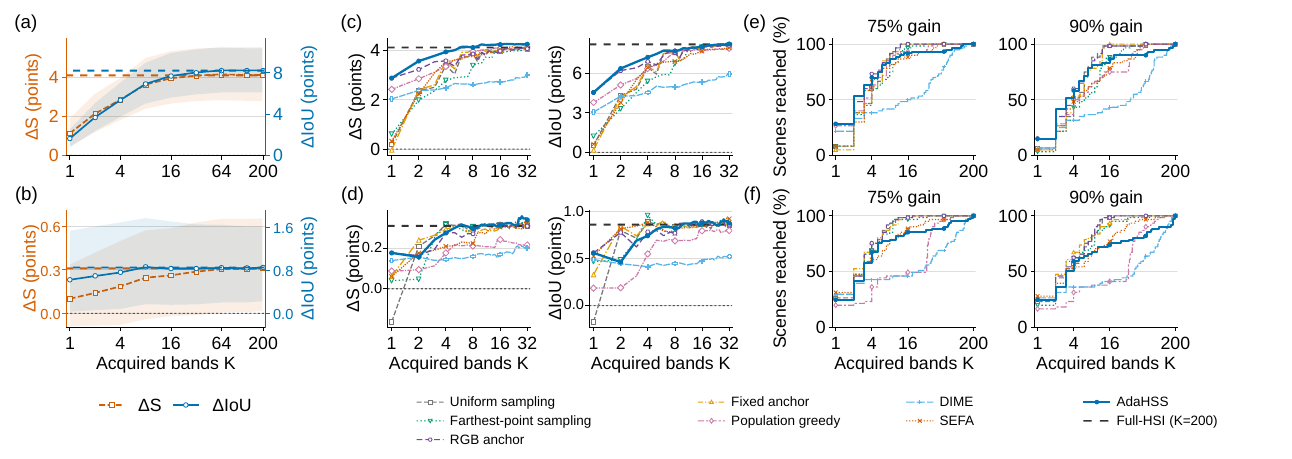}
  \caption{\textbf{Spectral benefit and scene-wise attainment} on HyperCOD (top) and
    HSOD-BIT-V2 (bottom). (a,b) RGB-relative gains for ten random subsets per scene and
    budget. (c,d) Quality--budget curves of eight acquisition rules. (e,f)
    Percentage of positive-gain scenes that have reached
    75\% or 90\% of their full-spectrum IoU gain at some budget up to $K$.}
  \label{fig:quality_cost}
\end{figure*}
\paragraph{Dense spectra improve a strong RGB model.}
With all 200 bands, AdaHSS reaches 68.745 IoU and 87.570 S-measure on HyperCOD, against
60.555 and 83.472 for the SAM3-UNet it builds on. On HSOD-BIT-V2 the IoU margin is 0.850
(\cref{tab:prediction}) and the S-measure margin 0.309.

\paragraph{A few random bands retain most of the gain.}
Let $\bar q_{K}$ denote the mean IoU with $K$ acquired bands. The retained fraction of the full HSI
gain is $\rho_{K}=(\bar q_{K}-\bar q_{0})/(\bar q_{200}-\bar q_{0})$. Averaging over 10 random band
subsets per scene, AdaHSS reaches 68.214 IoU with 16 bands on HyperCOD with
$\rho_{16}=93.5\%$. On HSOD-BIT-V2,
$\rho_{16}$ reaches 97.7\% of a smaller gain (79.428, 80.259 and 80.279 IoU at $K=0$, 16
and 200, respectively). \cref{fig:quality_cost}(a,b) shows the curves. Most of the
segmentation benefit therefore does not require dense hyperspectral input.

\begin{table*}[t]
  \centering
  \caption{\textbf{Acquisition with a common AdaHSS predictor.} ``Set'' rules build
    independent sets per budget, whereas ``Nested'' rules extend one sequence.
    S-/IoU-area: $\nauc_{q,16}$ (\cref{eq:nauc}). IoU@$K$: IoU with $K$ bands.
    Scores in points ($\uparrow$: better).
  \best{Red}/\second{blue}: best/second best.}
  \label{tab:acquisition}
  \footnotesize
  \setlength{\tabcolsep}{4.0pt}
  \begin{tabular}{llrrrrrrrr}
    \toprule
                            &        & \multicolumn{4}{c}{HyperCOD} & \multicolumn{4}{c}{HSOD-BIT-V2} \\
    \cmidrule(lr){3-6}\cmidrule(lr){7-10}
    Method                  & Form   & S-area$\uparrow$             & IoU-area$\uparrow$ & IoU@2$\uparrow$ & IoU@8$\uparrow$ & S-area$\uparrow$ & IoU-area$\uparrow$ & IoU@2$\uparrow$ & IoU@8$\uparrow$ \\
    \midrule
    Uniform sampling        & Set    & 86.697                       & 66.983             & 64.865          & 68.160          & 91.386           & 80.183             & 80.236          & \best{80.280} \\
    Farthest-point sampling & Nested & 86.454                       & 66.552             & 63.844          & 67.314          & 91.386           & 80.199             & 79.922          & 80.252 \\
    Fixed anchor            & Set    & 86.792                       & 66.976             & 64.706          & 68.125          & 91.389           & \second{80.212}    & \best{80.273}   & \best{80.280} \\
    Population greedy       & Nested & 87.022                       & 67.280             & 65.666          & \second{68.202} & 91.309           & 80.018             & 79.621          & 80.127 \\
    DIME                    & Nested & 85.969                       & 65.272             & 64.807          & 65.510          & 91.278           & 79.861             & 79.876          & 79.875 \\
    SEFA                    & Nested & 86.794                       & 66.722             & 64.324          & 67.453          & 91.355           & \best{80.218}      & \second{80.249} & 80.199 \\
    RGB anchor              & Set    & \second{87.036}              & \second{67.527}    & \second{66.768} & 68.127          & \second{91.391}  & 80.205             & 80.209          & 80.203 \\
    AdaHSS                  & Nested & \best{87.346}                & \best{67.746}      & \best{66.913}   & \best{68.253}   & \best{91.401}    & 80.203             & 79.892          & \second{80.259} \\
    \bottomrule
  \end{tabular}
\end{table*}

\begin{table*}[t]
  \centering
  \caption{\textbf{Ablation experiments.} The first row in each panel is full AdaHSS, and
    others change only the listed components (``$\cdot$'': unchanged, \#\,chg.: count).
    (a) Deep/shallow: four dilated/two plain $3{\times}3$ convolutions.
    IoU@$K$ averages five random band subsets per scene, and parameters exclude the frozen
    RGB model. (b) Policies share the predictor, label protocol and training length.
    Maps/Images denote visible probability maps/acquired images. Removed inputs are zeroed,
    and RGB/history only replaces
  $\hat M_{t}$ by $\hat M_{0}$. Scores are points.}
  \label{tab:ablation}
  \footnotesize
  (a) Predictor components\\[2pt]
  \setlength{\tabcolsep}{3.5pt}
  \begin{tabular}{lccccc rrrr}
    \toprule
    Variant            & Encoder & 5th channel      & Pooling  & Fusion stages & \#\,chg. & Params (k) & IoU@2  & IoU@16 & IoU@200 \\
    \midrule
    AdaHSS             & deep    & residual $e_{a}$ & mean+max & 5             & 0        & 165.4      & 64.355 & 68.345 & 68.745 \\
    Duplicate channel  & $\cdot$ & copy of $y_{a}$  & $\cdot$  & $\cdot$       & 1        & 165.4      & 63.323 & 67.849 & 68.341 \\
    No 5th channel     & $\cdot$ & none             & $\cdot$  & $\cdot$       & 1        & 164.8      & 63.223 & 67.500 & 67.857 \\
    Mean pooling       & $\cdot$ & $\cdot$          & mean     & $\cdot$       & 1        & 165.4      & 63.919 & 66.789 & 66.973 \\
    Final-stage fusion & $\cdot$ & $\cdot$          & $\cdot$  & 1 (last)      & 1        & 148.5      & 63.697 & 67.623 & 68.253 \\
    Shallow encoder    & shallow & none             & $\cdot$  & $\cdot$       & 2        & 59.6       & 62.754 & 66.525 & 67.051 \\
    \bottomrule
  \end{tabular}\\[6pt]
  \begin{minipage}[t]{0.595\textwidth}
    \centering
    (b) Policy components\\[2pt]
    \setlength{\tabcolsep}{1.5pt}
    \begin{tabular}{lccccc rr}
      \toprule
      Variant               & Maps                    & Images     & Scorer      & Evidence            & \#\,chg. & S-area & IoU-area \\
      \midrule
      AdaHSS                & $\hat M_{0},\hat M_{t}$ & \checkmark & cross-attn. & CNN $3{\times}4$    & 0        & 87.346 & 67.746 \\
      RGB/history only      & $\hat M_{0}$            & --         & $\cdot$     & $\cdot$             & 2        & 86.839 & 66.961 \\
      Map-only              & $\cdot$                 & --         & $\cdot$     & $\cdot$             & 1        & 87.014 & 67.205 \\
      Image-only            & none                    & $\cdot$    & $\cdot$     & $\cdot$             & 1        & 86.865 & 67.100 \\
      Pooled cand.\ head    & $\cdot$                 & $\cdot$    & MLP         & $\cdot$             & 1        & 86.729 & 66.798 \\
      Deep evidence encoder & $\cdot$                 & $\cdot$    & $\cdot$     & deeper $6{\times}8$ & 2        & 87.037 & 67.350 \\
      \bottomrule
    \end{tabular}
  \end{minipage}\hfill
  \begin{minipage}[t]{0.395\textwidth}
    \centering
    \captionof{table}{\textbf{Simulated tunable filter on HyperCOD.} 61 equal-exposure Gaussian
      settings (\cref{eq:gaussian}). $K$ counts captures, and areas cover $K\le16$.
    Scores: points ($\uparrow$).}
    \label{tab:encoder}
    \setlength{\tabcolsep}{2.5pt}
    \begin{tabular}{lrrrr}
      \toprule
      Method           & S-area & IoU-area & IoU@2  & IoU@4 \\
      \midrule
      Uniform sampling & 86.345 & 66.355   & 63.689 & 66.380 \\
      Farthest-point   & 86.145 & 66.001   & 63.279 & 64.869 \\
      RGB anchor       & 86.587 & 66.795   & 65.641 & 66.782 \\
      AdaHSS           & 86.618 & 66.728   & 66.274 & 66.923 \\
      \bottomrule
    \end{tabular}
  \end{minipage}
\end{table*}

\subsection{Acquisition at matched budgets}
\label{sec:acquisition_results}
\paragraph{Compared acquisition rules.}
\emph{Uniform sampling} takes $K$ evenly spaced settings from
the first to the last. \emph{Farthest-point sampling} starts at the central band
(698.5\,nm) and adds the band farthest in wavelength from all acquired ones. \emph{Fixed
anchor} is the RGB-anchor (\cref{sec:policy}) with one anchor for all
scenes, chosen for mean S-area on training scenes. \emph{Population greedy} is one shared
order that repeatedly adds the largest mean S-measure gain band on training
scenes. DIME~\citep{gadgil2024dime} and SEFA~\citep{norcliffe2025sefa} are
active feature acquisition methods adapted to segmentation and trained for 1,500 and
20,000 updates (Supp.\ Sec.~B).

\paragraph{AdaHSS improves the HyperCOD quality--budget curve.}
AdaHSS reaches 87.346 S-area and 67.746 IoU-area, leading uniform sampling by 0.649 and
0.763 points (\cref{tab:acquisition}). It also beats
the adapted DIME and SEFA and the strongest scene-independent rule, population greedy, by
0.324 S-area and 0.466 IoU-area, with paired 95\% intervals above zero (Supp.\ Tab.~S6). It has the highest S-measure and IoU at every reported budget
from 2 to 32 (\cref{fig:quality_cost}(c), Supp.\ Tab.~S5).

\paragraph{The advantage appears at very small budgets.}
Over uniform sampling, whose single band at $K=1$ is the 400\,nm endpoint, AdaHSS gains
4.03 IoU with one band, 2.05 with two and 0.75 with
four, but 0.09 at 8 and 16. Budgets $K\le4$ supply 73\% of the IoU-area gain. With one or
two captures, the choice decides whether the spectral region that separates the object
is observed at all, and that region differs between scenes. As $K$ grows, any
well-spread set covers it: uniform sampling at $K=8$ is within 0.59 IoU of all 200
bands. At $K=2$ AdaHSS leads population greedy by 1.25 IoU but the RGB anchor, which
shares its first choice, by 0.15, so the early gain comes mostly from the
scene-specific first measurement.

\paragraph{Most scenes need few measurements.}
For each HyperCOD scene with dense gain $\delta_{i}=q_{i}(200)-q_{i}(0)>0$, we record the first
$k$ with $q_{i}(k)\ge q_{i}(0)+\alpha\delta_{i}$ across each rule's evaluated budgets. AdaHSS
reaches $\alpha=75\%$ and $90\%$ at median
budgets of 2 and 3 bands, against 4 and 6 for farthest-point sampling
(\cref{fig:quality_cost}(e)).

\paragraph{HSOD-BIT-V2 leaves little room for selection.}
On HSOD-BIT-V2, uniform sampling obtains nearly the full 0.85-point gain at two bands
(\cref{tab:prediction,tab:acquisition}). AdaHSS and uniform sampling differ by 0.020
IoU-area, while all rules lie within 0.36 (\cref{fig:quality_cost}(d,f)): salient objects
are largely separable in RGB here.

\paragraph{Computation.}
On one NVIDIA A100 GPU, an AdaHSS decision takes about 6\,ms, and a 16-capture
HyperCOD rollout with a segmentation after every capture takes 0.48\,s, against 0.29\,s
for uniform sampling with the same encoding and segmentation and 3.5\,s for SEFA
(Supp.\ Tab.~S8). Exposure and filter
switching, omitted in simulation, add the same time per capture to every rule.

\subsection{Ablations}
\label{sec:ablations}

\paragraph{Predictor.}
In \cref{tab:ablation}(a), mean-only pooling costs 1.556 IoU@16 and a shallow encoder
without the fifth channel 1.820, with paired 95\% intervals exclude zero for both (Supp.\
Tab.~S7). The pooling loss grows from 0.44 IoU at two bands to 1.77 at 200: averaging
dilutes evidence present in few bands, which the maximum keeps. Final-stage fusion and a
parameter-matched duplicate of $y_{a}$ in place of the residual cost 0.722 and 0.497
IoU@16, with intervals that include zero, while the duplicate costs 1.03 IoU@2 with interval
$[0.24, 1.87]$, so the residual helps at small budgets. Bands from another
scene reduce IoU@16 to 51.532, while 16 all-zero images give 59.698, near the RGB-only
60.564, so the branch reads scene-aligned evidence (Supp.\ Tab.~S3).

\paragraph{Policy.}
In \cref{tab:ablation}(b), removing all feedback (RGB/history only) lowers IoU-area by
0.784, so the policy uses what it has measured. Map-only and image-only policies trail by
0.540 and 0.645, so acquired images carry information beyond their predictions, and
without maps the loss concentrates at small budgets (1.54 IoU@2, 0.10 IoU@16), where the
object must be located from RGB features alone. Image-only rollouts are 1.31$\times$
faster but only 0.118 IoU-area above uniform sampling (Supp.\ Sec.~F). A pooled candidate head instead of cross-attention costs 0.948, and a deeper
evidence encoder is slightly worse ($-$0.310 S-area, Supp.\ Tab.~S6).

\paragraph{Scene conditioning without feedback.}
RGB and fixed anchors (\cref{tab:acquisition}) differ only in whether the anchor comes
from this scene: the RGB anchor gains 0.551 IoU-area, and giving each scene another test
scene's anchor lowers it by 0.395 (Supp.\ Tab.~S6), so the first choice is
scene-specific. Feedback and nested sets add a further 0.310 S-area $[0.02, 0.65]$ and
0.219 IoU-area, whose interval includes zero (Supp.\ Tab.~S6).

\subsection{Tunable-filter simulation}
\label{sec:encoder_experiment}
\begin{figure}[t]
  \centering
  \includegraphics[width=0.85\linewidth]{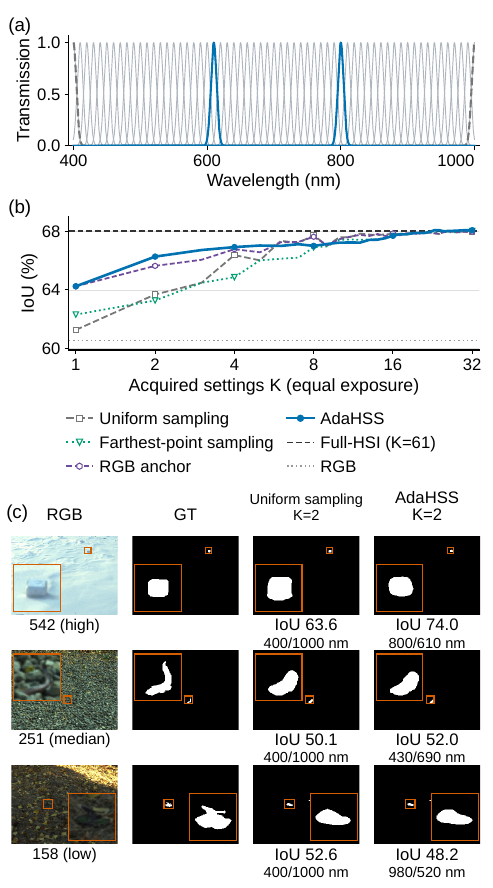}
  \caption{\textbf{Simulated tunable filter on HyperCOD.}
    (a) The 61 Gaussian responses (10\,nm spacing and FWHM), with highlights marking the uniform
    and AdaHSS settings for scene 542.
    (b) Mean IoU over 70 test scenes versus number of settings, using the same
    predictor trained on Gaussian measurements.
    (c) RGB, GT and $K=2$ predictions for the scenes with the highest, median and lowest
    AdaHSS--uniform S-area gain (542/251/158), rotated $90^\circ$ clockwise. IoUs and
  filter centers appear below.}
  \label{fig:encoder}
\end{figure}

With the predictor and policy retrained on the 61 Gaussian settings of \cref{eq:gaussian}
(policy labels recomputed with the Gaussian-setting predictor), all settings give 68.014
IoU against 60.535 with RGB alone.
With two captures, AdaHSS reaches 66.274 IoU against 63.689 for two uniformly spaced
settings, a gain of 2.585 points with interval $[1.130, 4.221]$
(\cref{tab:encoder,fig:encoder}, Supp.\ Tab.~S10). Uniform sampling is ahead at 8
and 16 captures, so the IoU-area gain over $K\le16$ is 0.373 with an interval including
zero, and the RGB anchor reaches similar IoU-area (66.795 vs.\ 66.728).
Feedback adds 0.63 IoU over the RGB anchor at $K=2$, and the two rules converge by four
captures.

\section{Discussion and Conclusion}
\label{sec:conclusion}
AdaHSS treats hyperspectral bands as measurements that supplement RGB. On HyperCOD, a few
captures recover most of the gain of a 200-band cube, and the feedback policy improves
the quality--budget curve over uniform, farthest-point and population-greedy orders, most
strongly at one to four captures, where a scene-specific first choice from RGB supplies
much of the gain. Later choices use both acquired images and their predictions. The
small-budget advantage carries over to LCTF-like Gaussian responses, and the formulation
applies to other programmable spectral filters.

\paragraph{Limitations.}
The method is tested only with a simulated device: captures are noise-free bands or
filtered combinations of the stored cube, pixel-aligned with the released RGB image,
with equal exposure and no switching time. Misregistration is the main sensitivity
(a one-pixel shift on the model grid keeps 69\% of the IoU-area gain, Supp.\ Tab.~S12), and a real LCTF's
wavelength-dependent transmission would make per-capture exposure differ. A calibrated
physical tunable-filter camera is the next step. All models use one training seed, so
the intervals reflect test-scene variation only. A few scenes need many captures under
the myopic policy, which non-myopic reinforcement learning might address. On HSOD-BIT-V2 the dense spectral gain is only 0.85 IoU, which leaves little
room for acquisition; harder hyperspectral datasets and tasks, such as multi-class
material segmentation, are needed.

\label{main:end}
\clearpage
\section*{LLM Usage Statement}
OpenAI Codex agent assisted with experiment code implementation and data analysis.
OpenAI Codex agent assisted with drafting, editing and reviewing the manuscript,
integrating supplied experimental tables and figures.
OpenAI image generation model assisted the demo and conceptual illustrations in
Figure~\ref{fig:hero} and Figure~\ref{fig:method}.
The authors reviewed and verified all AI-assisted content and take full responsibility
for the entire submission.

{\small
  \bibliographystyle{ieeenat_fullname}
  \bibliography{references}
}

\clearpage
\raggedbottom
\maketitlesupplementary
\appendix
\setcounter{table}{0}
\setcounter{figure}{0}
\setcounter{equation}{0}
\renewcommand{\theHtable}{supp.\arabic{table}}
\renewcommand{\theHfigure}{supp.\arabic{figure}}
\renewcommand{\theHequation}{supp.\arabic{equation}}
\renewcommand{\thetable}{S\arabic{table}}
\renewcommand{\thefigure}{S\arabic{figure}}
\renewcommand{\topfraction}{0.95}
\renewcommand{\dbltopfraction}{0.95}
\renewcommand{\textfraction}{0.04}
\renewcommand{\floatpagefraction}{0.7}
\renewcommand{\dblfloatpagefraction}{0.7}
\renewcommand{\theequation}{S\arabic{equation}}
\section{Detailed Architectures}
\label{app:implementation}
\label{app:architectures}
\begin{figure*}[!t]
  \centering
  \includegraphics[width=\textwidth]{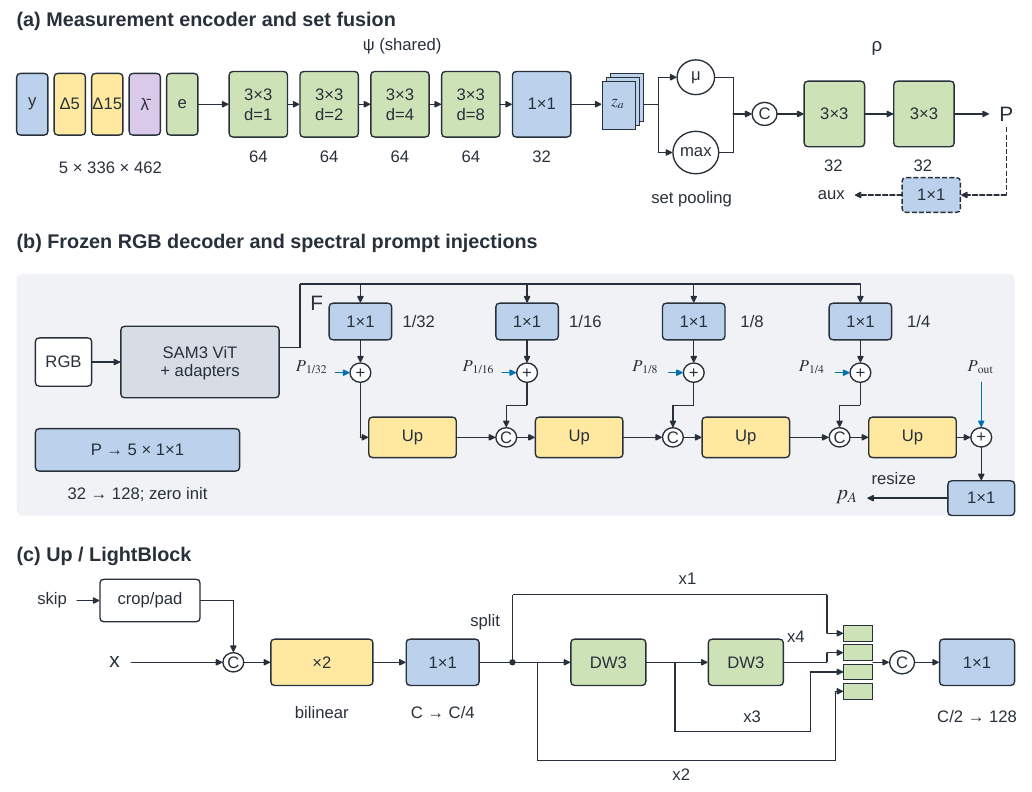}
  \caption{\textbf{Detailed spectral set predictor.} (a) A shared measurement encoder reads the acquired image, two local contrasts, normalized wavelength and its RGB-fit residual. Mean/max pooling produces the set prompt; sums and maxima can be updated incrementally. (b) Independent projections inject this prompt into four feature levels and the final decoder output; projection subscripts identify their target scales. (c) Up block and LightBlock. The dashed auxiliary head is used only in training. Colors follow the main architecture figure.}
  \label{fig:predictor_detail}
\end{figure*}

\begin{figure*}[!t]
  \centering
  \includegraphics[width=\textwidth]{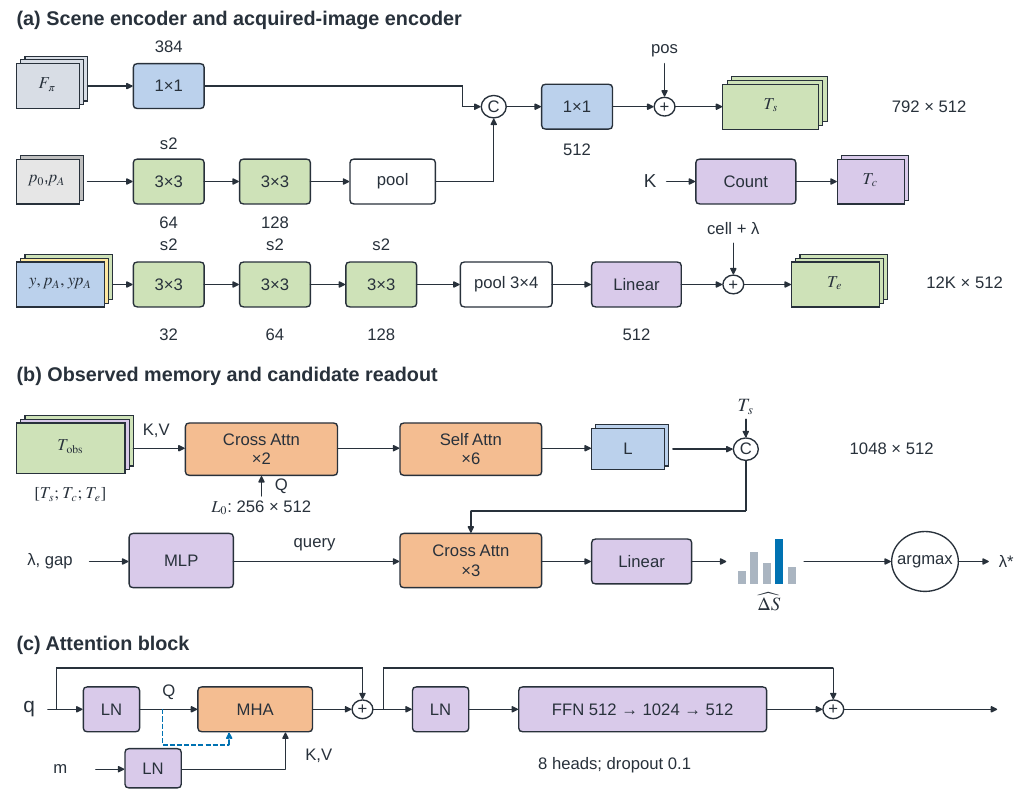}
  \caption{\textbf{Feedback policy implementation.} (a) RGB features and probability maps form scene tokens; each acquired image contributes twelve spatial evidence tokens. (b) Learned latents read the observed memory and undergo self-attention. Candidate queries attend to the processed latents and the original scene tokens. $T_{s}$, $T_{e}$ and $T_{c}$ denote scene, evidence and count tokens. (c) Pre-normalized attention block; cross-attention reads memory $m$, and the dashed blue branch shows self-attention.}
  \label{fig:policy_detail}
\end{figure*}

\Cref{fig:predictor_detail,fig:policy_detail} give the layers and tensor sizes of the
predictor, built on SAM3-UNet~\citep{xiong2025sam3unet}, and of the policy, which uses a
Perceiver-style latent bottleneck~\citep{jaegle2022perceiverio}.

\paragraph{Predictor.}
The measurement encoder and $\rho$ use group normalization with eight groups and GELU;
LightBlock uses batch normalization and GELU. The five prompt projections are
zero-initialized, so training starts from the frozen RGB model's output. The set prompt
$P=\rho([z_{\mathrm{sum}}/n,z_{\max}])$, $h_{\A}$ in the main paper, depends on the acquired
set only through the count $n$, the running sum $z_{\mathrm{sum}}$ and the elementwise maximum
$z_{\max}$ of the encodings, so each new image is encoded once; with no acquisition the
spectral branch is skipped.

\paragraph{Policy.}
We write $p_{0}$ and $p_{A}$ for the predictor's probability maps from RGB alone and from
the acquired set $A$ ($\hat M_{0}$ and $\hat M_{t}$ in the main paper), and $K=|A|$. Scene
tokens use the original frozen SAM3 image encoder, without the SAM3-UNet task adapters. The wavelength code is $[\sin(2^j\pi\bar\lambda_{a}),\cos(2^j\pi\bar\lambda_{a})]$,
$j=0,\ldots,7$. A candidate query adds the distance to the nearest acquired wavelength, and
the count token projects $[K/32,\mathbf1(K=0)]$. The evidence encoder does not share
weights with the predictor's measurement encoder; because its input contains $p_{A}$,
acquired images are re-encoded whenever the prediction changes. Repeated attention blocks
have independent weights.

\section{Training and Evaluation Protocols}
\label{app:training}
\begin{figure*}[!t]
  \centering
  \includegraphics[width=\textwidth]{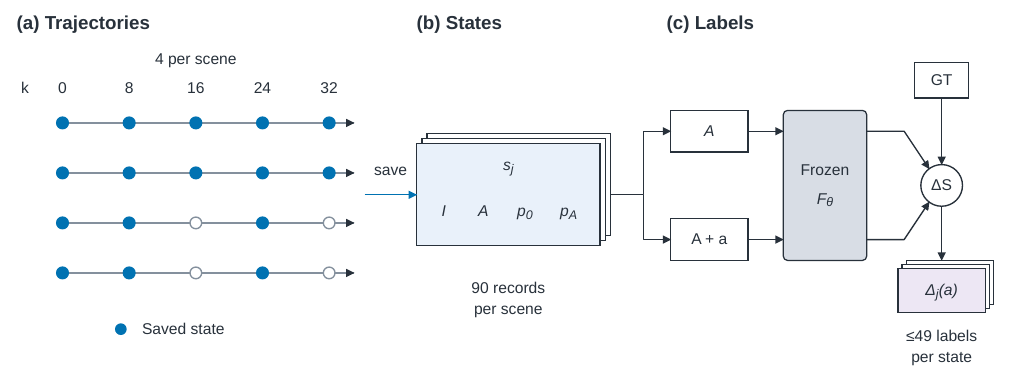}
  \caption{\textbf{Offline construction of policy supervision.} (a) Four random acquisition trajectories per scene provide states at selected steps $k$. Filled dots mark stored states; intermediate steps are omitted. (b) The 90 records per scene contain RGB $I$, acquired images and wavelengths from $A$, and prediction maps $p_0,p_A$. (c) For each state, the frozen predictor evaluates the current set and separate additions of up to 49 candidates. Comparison with the training mask gives their one-step S-measure gain labels $\Delta_j(a)$.}
  \label{fig:offline_training}
\end{figure*}

\paragraph{Predictor training.}
Each sample draws an acquired set independently. The empty set has probability 0.1.
Conditional on a nonempty set, 70\% draw $K$ uniformly from 1 through 16; the remaining
30\% draw a rounded log-uniform count from 17 through $L$, where $L=200$ for narrowband
and 61 for Gaussian settings. Settings are sampled without replacement.
Horizontal and vertical flips are applied consistently to images and masks. Valid image
content occupies $336\times455$ pixels of the $336\times462$ canvas. Training minimizes
the segmentation loss plus 0.4 times the loss of an auxiliary $1\times1$ mask head on $P$.
The RGB model stays frozen.

\paragraph{Policy training states and objective.}
\Cref{fig:offline_training} illustrates offline policy supervision. Each training
scene generates four random acquisition trajectories. Step $k$ has an acquired set
$A$ of $k$ settings; its measurements, RGB and RGB-only/current prediction maps form
the state. We save steps 0--15, 20 and 24 from all four trajectories, and steps
16--19, 21--23, 28 and 32 from the first two, yielding 90 state records per scene.
Each record includes $\min(49,L-k)$ randomly sampled unacquired candidates, where $L$ is
the number of available settings, each labeled with the one-step gain of main Eq.~(7)
computed by the final frozen predictor at model resolution. Each update draws 64 records
uniformly from the pooled training scenes and applies the Huber loss of main Eq.~(8). The
narrowband setup yields 25,200 records and 1,234,800 labels on HyperCOD and 36,000 records
and 1,764,000 labels on HSOD-BIT-V2; the Gaussian setup yields 25,200 records and
1,156,400 labels.

\paragraph{DIME adaptation.}
DIME~\citep{gadgil2024dime} trains the same width-512 feedback architecture with four map inputs:
$p_{0}$, $p_{A}$, $p_{A}-p_{0}$ and $4p_{A}(1-p_{A})$. Each update samples 32 scenes and follows a
32-step epsilon-greedy trajectory. The selected candidate's target is 1,000 times the
reduction in the frozen predictor's pixelwise binary cross entropy; the mean squared error (MSE)
is averaged over the 32 acquisition steps before one optimizer update. Exploration starts
at $\epsilon=0.05$ and is multiplied by 0.2 whenever the rollout score on a fixed subset
of 24 training scenes, computed every 100 updates, stops improving. The final 1,500-update model is evaluated.

\paragraph{SEFA adaptation.}
SEFA~\citep{norcliffe2025sefa} uses one four-channel Gaussian latent group per band and an
always-observed 16-channel RGB group on a $24\times33$ grid. Its encoder width is 64;
the predictive network uses width 384 and four blocks, producing $48\times66$ logits.
Acquired-set size is uniform on 0--32 with probability 0.75 and on 33--200 otherwise;
bands are uniform without replacement. Training minimizes the negative log-likelihood (NLL)
of the eight-sample predictive mixture plus $10^{-3}$ times the Gaussian-prior
Kullback--Leibler (KL) divergence,
each normalized by the number of output pixels. Acquisition averages normalized latent
gradient magnitudes over 16 latent draws and 48 strided output locations. SEFA's own
segmentation head serves only for training and selection; its selected bands are scored
with the same frozen AdaHSS predictor as every other acquisition rule.

\paragraph{Optimization settings.}
\Cref{tab:training_recipes} gives the AdamW~\citep{loshchilov2019adamw} recipes, shared by
both datasets. For the three acquisition learners, the
learning-rate multiplier at update $t$ is
\begin{equation}
 \eta_{t}/\eta_{0}=\min\!\left(1,\frac{t+1}{w}\right)
 \left[0.01+0.99\frac{1+\cos(\pi t/T)}2\right],
\end{equation}
where $t=0,\ldots,T-1$, $w$ is the warmup length and $T$ the number of updates.
Gradients are clipped to norm one. The predictor instead uses epoch-wise cosine
annealing to $10^{-7}$.

\paragraph{Segmentation loss.}
$\Lseg$ is the boundary-weighted binary cross entropy plus soft-IoU loss of
F$^3$Net~\citep{wei2020f3net}, computed at model resolution with pixel weights
$w(p)=1+5\,|\bar M(p)-M(p)|$, where $\bar M$ is the $31\times31$ zero-padded box average of
the mask $M$.

\paragraph{Segmentation baselines.}
The eight reproduced RGB and hyperspectral baselines start from their official pretrained
weights and train for 150 epochs. Their source batch sizes, learning rates and schedule
shapes are retained, with schedules compressed into this common endpoint. All use the
same $336\times455$ image content; hyperspectral inputs are area-averaged to this grid.
Reported checkpoints are the final epoch.

\paragraph{Scoring and aggregation.}
S-measure~\citep{fan2017structure} scores structural similarity; mean E-measure averages
enhanced alignment~\citep{fan2018enhanced} over 256 thresholds. IoU thresholds the
probability at 0.5. Adaptive F-measure~\citep{achanta2009frequency} uses $\beta^2=0.3$
and the threshold $\min(2\bar p,1)$, where $\bar p$ is the image's mean predicted
probability. MAE is the mean absolute error of the probability map. All scores are
computed at the original ground-truth resolution without per-image normalization of the
probabilities. S, E, IoU and F are multiplied by 100 and reported in points; MAE stays
on $[0,1]$. Test scenes are weighted equally; with random subsets, subsets are first
averaged within each scene.

For $q_{i}(k)$ the quality in points on scene $i$ at budget $k$, the per-scene area is
\begin{equation}
 \nauc_{q,16}(i)=\frac{1}{16}\sum_{k=0}^{15}\frac{q_{i}(k)+q_{i}(k+1)}{2}.
 \label{eq:supp_area}
\end{equation}
S-area and IoU-area are the scene means of this area for S-measure and IoU, as in the
main paper. All 95\% intervals in this supplement are paired scene-bootstrap intervals:
test scenes are resampled 10,000 times, with the same resampled scenes for both methods.

\paragraph{Random subsets and reference scores.}
The sparse-quality results in \cref{tab:sparse_full} and main Fig.~3(a,b) average ten
fixed random subsets per scene at each intermediate budget, and the shaded bands in that
figure are 95\% intervals; the predictor ablations
(main Table~3(a), \cref{tab:predictor_intervals}) and content controls (\cref{tab:content})
use five. The RGB-only HyperCOD IoU differs by less than 0.03 points between evaluation
runs, and each gain uses the RGB-only score of its own run. The masks in
\cref{fig:spectral_evidence,fig:failure_analysis,fig:encoder_extended} are recomputed at
full precision, so their printed IoUs differ from the tables by up to 0.9 points, mostly on
thin or small targets.

\section{Spectral Evidence and Predictor Analysis}
\label{app:predictor_analysis}
\begin{figure*}[!t]
  \centering
  \includegraphics[width=\textwidth]{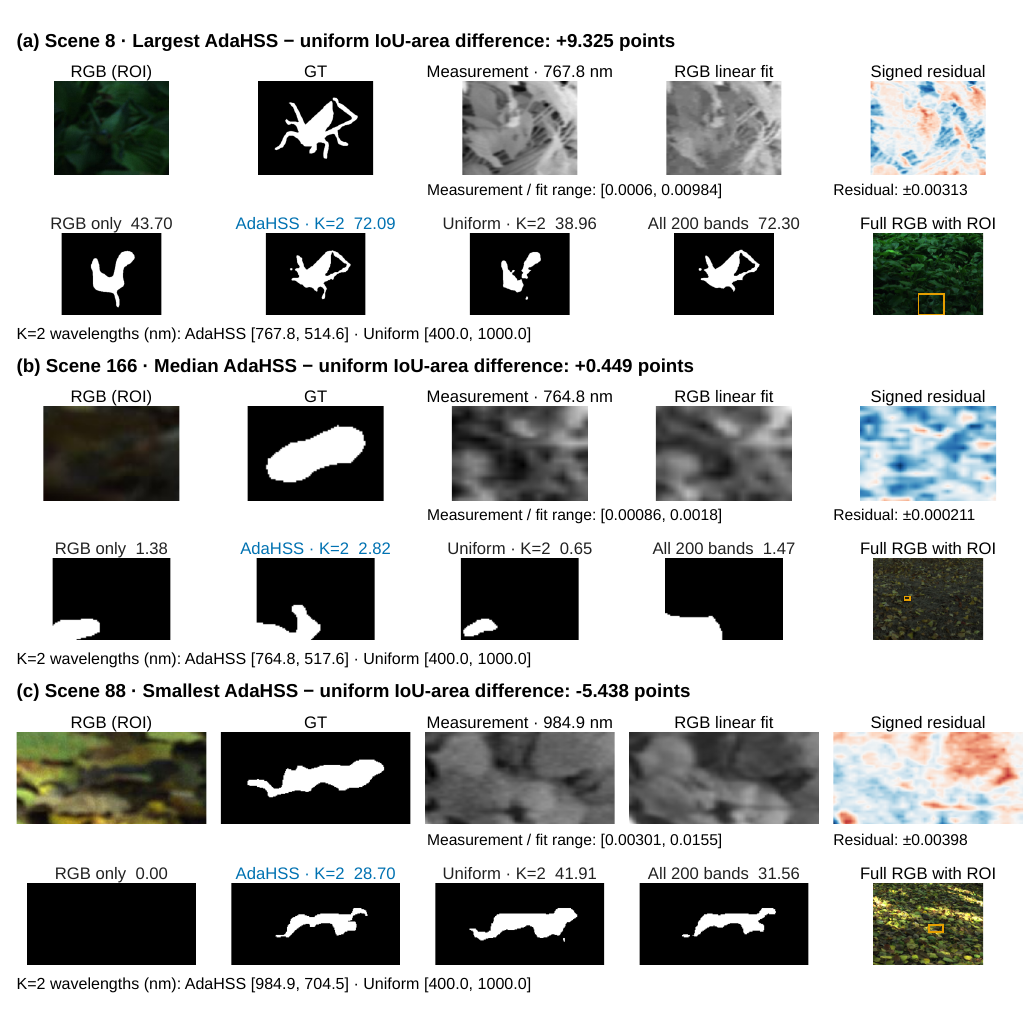}
  \caption{\textbf{Scene-aligned spectral evidence.} HyperCOD scenes with the largest,
  middle-ranked and smallest AdaHSS-minus-uniform IoU-area difference are shown in
  (a)--(c). Each upper row shows a region of interest (ROI) in RGB, the ground truth, the
  first AdaHSS measurement, its RGB linear fit and the signed residual (blue negative, red
  positive). Measurement and fit share a display range; each residual scale is symmetric about zero. Lower
  rows compare binary predictions at threshold 0.5 and locate the ROI in the full RGB
  image. All panels are rotated $90^\circ$ clockwise. Printed values are full-image IoU
  points, not crop scores. Scene numbers are dataset file identifiers.}
  \label{fig:spectral_evidence}
\end{figure*}

\begin{table*}[t]
  \centering\small
  \caption{\textbf{Sparse predictor quality.} IoU in points, averaged over ten fixed
    random subsets per scene at each intermediate budget. Gain retained@16 is
    $(\bar q_{16}-\bar q_{0})/(\bar q_{200}-\bar q_{0})$, where $\bar q_{K}$ is the mean IoU with
  $K$ bands and $\bar q_{0}$ the RGB-only IoU.}
  \label{tab:sparse_full}
  \textit{HyperCOD}\\[3pt]
  \resizebox{\textwidth}{!}{
\begin{tabular}{lrrrrrrrrr}
  \toprule
  Predictor       & RGB IoU & IoU@1  & IoU@2  & IoU@4  & IoU@8  & IoU@16 & IoU@32 & IoU@200 & Gain retained@16 (\%) \\
  \midrule
  AdaHSS          & 60.535  & 62.156 & 64.208 & 65.873 & 67.456 & 68.214 & 68.553 & 68.745  & 93.5 \\
  \bottomrule
\end{tabular}
}\\[7pt]
  \textit{HSOD-BIT-V2}\\[3pt]
  \resizebox{\textwidth}{!}{
\begin{tabular}{lrrrrrrrrr}
  \toprule
  Predictor       & RGB IoU & IoU@1  & IoU@2  & IoU@4  & IoU@8  & IoU@16 & IoU@32 & IoU@200 & Gain retained@16 (\%) \\
  \midrule
  AdaHSS          & 79.428  & 80.052 & 80.122 & 80.189 & 80.289 & 80.259 & 80.257 & 80.279  & 97.7 \\
  \bottomrule
\end{tabular}
}
\end{table*}

\Cref{tab:sparse_full} gives the absolute IoU scores underlying main Fig.~3(a,b).

\paragraph{Predictor variants.}
The variants are those of main Table~3(a). \emph{Duplicate channel} replaces the residual
$e_{a}$ by a second copy of $y_{a}$, keeping the input width and parameter count.
\emph{No 5th channel} removes $e_{a}$. \emph{Mean pooling} feeds $[z_{\mathrm{sum}}/n,z_{\mathrm{sum}}/n]$
instead of $[z_{\mathrm{sum}}/n,z_{\max}]$ to $\rho$, keeping its 64-channel input. \emph{Final-stage fusion} keeps only
the projection after the last Up block. \emph{Shallow encoder} uses two plain
$3\times3$ convolutions and no fifth channel. All variants share the frozen RGB model.

\begin{table*}[t]
  \centering\small
  \caption{\textbf{Full-spectrum predictor metrics on HyperCOD} ($K=200$). S, mean E, IoU
  and adaptive F are in points; MAE is on $[0,1]$.}
  \label{tab:predictor_metrics}
  \setlength{\tabcolsep}{8pt}
  
\begin{tabular}{lrrrrr}
  \toprule
  Variant            & S-measure & Mean E-measure & IoU    & MAE     & Adaptive F \\
  \midrule
  AdaHSS             & 87.570 & 93.560  & 68.745 & 0.00161 & 66.680 \\
  Shallow encoder    & 87.041 & 93.327  & 67.051 & 0.00174 & 63.209 \\
  No 5th channel     & 87.375 & 93.355  & 67.857 & 0.00170 & 65.500 \\
  Duplicate channel  & 87.702 & 93.771  & 68.341 & 0.00161 & 66.634 \\
  Mean pooling       & 86.750 & 93.473  & 66.973 & 0.00169 & 66.225 \\
  Final-stage fusion & 87.407 & 94.151  & 68.253 & 0.00165 & 66.077 \\
  \bottomrule
\end{tabular}

\end{table*}

\begin{table}[t]
  \centering\small
  \caption{\textbf{Content controls on HyperCOD.} IoU in points with the scene's own
    measurements (True), the same settings taken from another test scene together with
    that scene's residuals (Wrong), or all-zero spectral inputs (Zero); the RGB
    input is always the scene's own. $K=200$ values come from a separate evaluation run
  and differ from \cref{tab:predictor_metrics} by at most 0.007 points.}
  \label{tab:content}
  \setlength{\tabcolsep}{3pt}
  \resizebox{\linewidth}{!}{
\begin{tabular}{lrrrrrr}
  \toprule
                    & \multicolumn{3}{c}{$K=16$} & \multicolumn{3}{c}{$K=200$} \\
  \cmidrule(lr){2-4}\cmidrule(lr){5-7}
  Predictor         & True    & Wrong          & Zero    & True     & Wrong           & Zero \\
  \midrule
  Shallow encoder   & 66.525  & 57.660         & 59.972  & 67.054   & 57.452          & 59.978 \\
  No 5th channel    & 67.500  & 57.222         & 59.845  & 67.857   & 57.094          & 59.757 \\
  Duplicate channel & 67.849  & 54.708         & 60.184  & 68.341   & 53.847          & 60.176 \\
  AdaHSS            & 68.345  & 51.532         & 59.698  & 68.752   & 50.565          & 59.651 \\
  \bottomrule
\end{tabular}
}
\end{table}

\paragraph{Metrics and content controls.}
With all 200 bands, AdaHSS has the highest IoU and adaptive F and ties the duplicate
channel on MAE (\cref{tab:predictor_metrics}). Final-stage fusion has the highest mean
E-measure but 0.49 lower IoU; the duplicate channel is 0.13 higher in S-measure but 0.40
lower in IoU. The paired intervals in \cref{tab:predictor_intervals} separate the
components. In IoU, mean/max pooling beats mean pooling and the deep encoder beats the
shallow one (both without the fifth channel) with intervals above zero; the advantages
over final-stage fusion and over the duplicate channel have intervals that include zero at
$K=16$ and 200. At $K=2$ the residual leads the duplicate channel by 1.03 IoU with an
interval above zero.
In the content controls (\cref{tab:content}), the drop from true to wrong-scene input at
$K=16$ grows from 8.9 points for the shallow encoder to 16.8 for AdaHSS, so the stronger
predictors rely more on spatially matching evidence.

\paragraph{Scene-aligned evidence.}
\Cref{fig:spectral_evidence} shows scenes 8, 166 (36th of 70) and 88, with IoU-area
differences of $+9.325$, $+0.449$ and $-5.438$ points over $K=0,\ldots,16$; predictions are
shown at $K=2$. In scene 8, the two acquired images recover much of the outline that the
RGB-only prediction misses; in scene 166, both predictions miss the small target; in scene
88, uniform sampling recovers more of the thin foreground. The residuals are spatially
structured in all three scenes, but whether that structure helps depends on the target.

\section{Acquisition Behavior and Failure Analysis}
\label{app:policy_analysis}
\paragraph{Compared rules.}
Uniform sampling, farthest-point sampling, fixed anchor, population greedy and the RGB
anchor are defined in main Secs.~3.3 and~4.3. Uniform sampling, fixed anchor and RGB
anchor build a separate set for each budget; the other rules extend one nested sequence.
\emph{Shuffled anchors} give each test scene the RGB anchor chosen for another test scene,
averaged over five fixed permutations of the scenes. The policy variants of main
Table~3(b) change one or two components of the input or architecture: \emph{RGB/history only} zeroes the acquired
images and replaces the current map by the RGB-only map in training and deployment, while
keeping wavelengths and the count; \emph{map-only} keeps $p_{0}$ and $p_{A}$ but replaces
each evidence input $[y_{a},p_{A},y_{a}\odot p_{A}]$ by $[0,p_{A},0]$; \emph{image-only} zeroes both
maps and uses $[y_{a},0,0]$, so acquisition needs no predictor (\cref{app:stress}); the \emph{pooled candidate head} replaces the three
candidate cross-attention blocks by an MLP on pooled latent and scene summaries; the
\emph{deep evidence encoder} uses a deeper CNN and a $6\times8$ token grid. Map-only and
image-only policies keep RGB features, wavelengths and the count.

\subsection{When each band is acquired}
\label{app:first_appearance}
\begin{figure*}[!t]
\centering
\includegraphics[width=\textwidth]{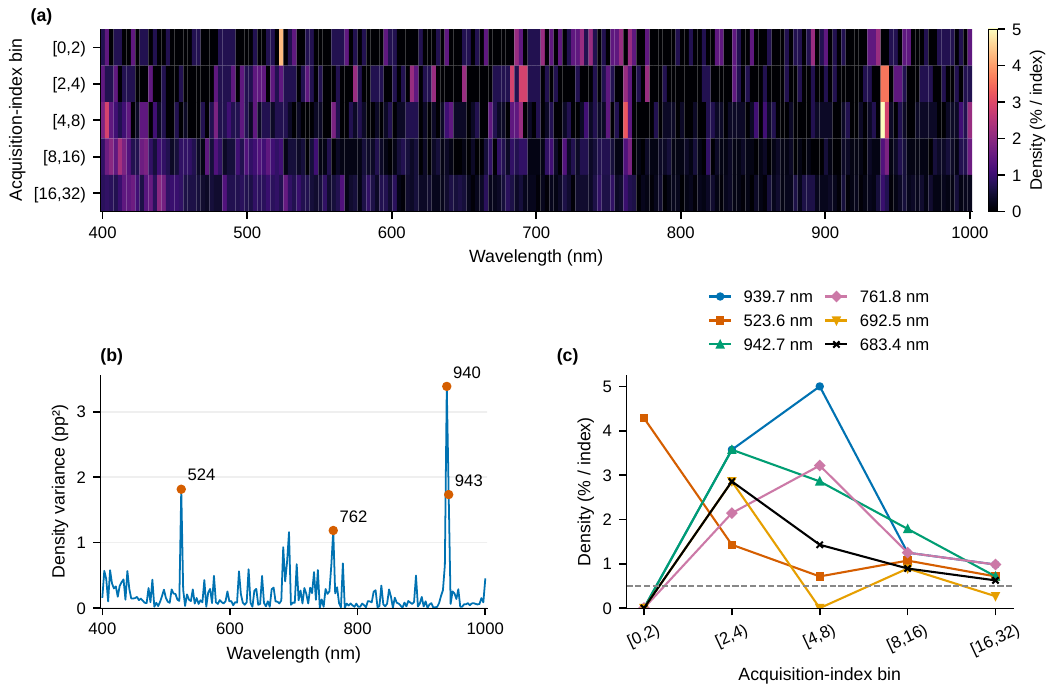}
\caption{\textbf{When each band is acquired on HyperCOD.} All 70 test scenes contribute
their first 32 AdaHSS acquisitions; acquisition indices are zero-based and bins are
left-closed. (a) For each band, the fraction of scenes that acquire it at an index in the
bin, divided by the bin width, in percent per acquisition index. (b) Variance of the
five bin densities; pp denotes percentage points. (c) Density profiles of the six bands
with the largest variance; the dashed line is the uniform-random level of $100/200=0.5$
percent per index.}
\label{fig:first_appearance}
\end{figure*}

Each band is acquired at most once. For each of the 70 HyperCOD test scenes, let $r_{ib}$
be the zero-based acquisition index of band $b$, considering indices 0 through 31. With
bins $\mathcal I_{j}=[0,2),[2,4),[4,8),[8,16),[16,32)$ of widths $w_{j}=2,2,4,8,16$, the
density is
\begin{equation}
 \nu_{bj}=\frac{1}{70w_{j}}\sum_{i=1}^{70}\mathbf{1}[r_{ib}\in\mathcal I_{j}].
 \label{eq:first_density}
\end{equation}
A scene that has not acquired band $b$ by $K=32$ contributes to no bin but stays in the
denominator, so $\sum_{j} w_{j}\nu_{bj}$ is the fraction of scenes that acquire $b$ within 32
steps. Uniform random ordering gives density $1/200$ per index. Bands are ranked by the
population variance of their five densities $\nu_{b1},\ldots,\nu_{b5}$.

\Cref{fig:first_appearance} shows that bands are preferred at different stages. The
523.6\,nm band peaks in the first two acquisitions, while 761.8 and 939.7\,nm peak at
indices 4--7. The six highest-variance bands are 939.7, 523.6, 942.7, 761.8, 692.5 and
683.4\,nm. The variance describes when a band is chosen, not how much it helps.

\begin{figure*}[!t]
  \centering
  \includegraphics[width=\textwidth]{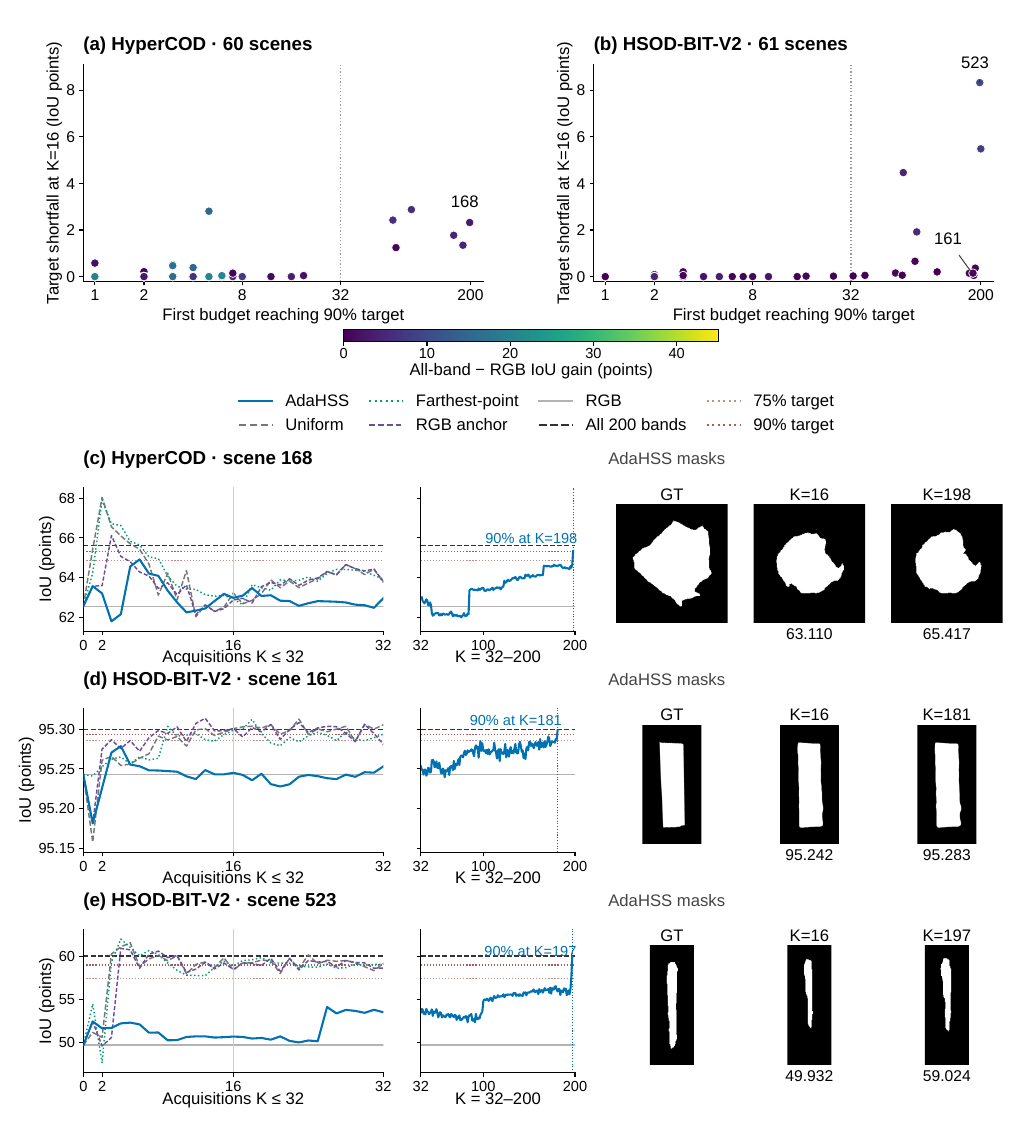}
  \caption{\textbf{Late first attainment and practical quality loss.}
  (a,b) Each scene whose full-spectrum IoU exceeds its RGB-only IoU is placed by its first
  budget reaching the 90\% target and by its IoU shortfall from that target at $K=16$;
  color gives the full-spectrum minus RGB gain. (c--e) Recorded trajectories separate
  sensitivity to a stringent target from substantial quality gaps. Each case shows the
  first 32 acquisitions and the continuation up to the first 90\% crossing. Uniform
  sampling and RGB anchor use a separate set at each budget. Right-hand panels show the
  same ROI in GT and AdaHSS masks at $K=16$ and at the crossing budget, with full-image
  IoU points.}
  \label{fig:failure_analysis}
\end{figure*}

\subsection{Capacity and training controls}
\begin{table}[t]
  \centering\small
  \caption{\textbf{Policy capacity and training controls on HyperCOD.} Params counts decision parameters, which
    exclude the frozen RGB encoder. Areas are in points.}
  \label{tab:policy_extensions}
  \setlength{\tabcolsep}{3pt}
  \resizebox{\linewidth}{!}{
\begin{tabular}{lrrr}
  \toprule
  Variant                    & Params & S-area & IoU-area \\
  \midrule
  AdaHSS                     & 24,852,481          & 87.346  & 67.746 \\
  Compact policy             & 6,513,665           & 87.113  & 67.385 \\
  Size-balanced state sampling & 24,852,481          & 87.056  & 67.421 \\
  Predictor features as evidence & 24,710,081          & 86.938  & 67.020 \\
  \bottomrule
\end{tabular}
}
\end{table}
\Cref{tab:policy_extensions} varies the policy's size, training distribution and image
encoder while keeping the stored states, labels and number of updates. The \emph{compact policy}
halves the attention width to 256 and uses 128 latent tokens, reducing decision
parameters from 24.85M to 6.51M; its IoU-area is 67.385 against 67.746, and the
paired advantage of AdaHSS, 0.361 [$-0.053$, 0.833], includes zero. \emph{Size-balanced state sampling} draws one of
the 27 stored prefix sizes uniformly before drawing a state, which lowers the share of
states with $K\le15$ from 71\% to 59\%; it reaches 67.421 IoU-area. \emph{Predictor features as
evidence} replaces the policy's evidence encoder by frozen features from the predictor's
measurement encoder and reaches 67.020; the advantage of AdaHSS has an interval above
zero (\cref{tab:policy_intervals}). Features trained for segmentation thus serve the policy
less well than its own evidence encoder, while the smaller network loses little.

\subsection{Complete acquisition scores and paired intervals}
\begin{table*}[t]
  \centering\small
  \caption{\textbf{Fixed-budget acquisition quality.} Each entry is S-measure / IoU in
  points with the common AdaHSS predictor.}
  \label{tab:fixed_budgets}
  \textit{HyperCOD}\\[3pt]
  \setlength{\tabcolsep}{7pt}
  
\begin{tabular}{lrrrrr}
  \toprule
  Method                  & S/IoU@2         & S/IoU@4         & S/IoU@8         & S/IoU@16        & S/IoU@32 \\
  \midrule
  Uniform sampling        & 85.821 / 64.865 & 86.836 / 67.029 & 87.322 / 68.160 & 87.413 / 68.507 & 87.520 / 68.661 \\
  Farthest-point sampling & 85.453 / 63.844 & 86.248 / 65.937 & 86.848 / 67.314 & 87.411 / 68.556 & 87.507 / 68.716 \\
  Fixed anchor            & 85.869 / 64.706 & 87.023 / 67.050 & 87.485 / 68.125 & 87.444 / 68.531 & 87.519 / 68.654 \\
  Population greedy       & 86.314 / 65.666 & 86.807 / 66.917 & 87.411 / 68.202 & 87.538 / 68.363 & 87.552 / 68.445 \\
  DIME                    & 85.847 / 64.807 & 85.944 / 65.103 & 86.068 / 65.510 & 86.192 / 65.897 & 86.463 / 66.516 \\
  SEFA                    & 85.701 / 64.324 & 86.994 / 66.992 & 87.263 / 67.453 & 87.487 / 68.245 & 87.602 / 68.487 \\
  RGB anchor              & 86.688 / 66.768 & 87.035 / 67.456 & 87.314 / 68.127 & 87.436 / 68.524 & 87.522 / 68.676 \\
  AdaHSS                  & 87.028 / 66.913 & 87.396 / 67.779 & 87.572 / 68.253 & 87.693 / 68.594 & 87.712 / 68.791 \\
  \bottomrule
\end{tabular}
\\[7pt]
  \textit{HSOD-BIT-V2}\\[3pt]
  
\begin{tabular}{lrrrrr}
  \toprule
  Method                  & S/IoU@2         & S/IoU@4         & S/IoU@8         & S/IoU@16        & S/IoU@32 \\
  \midrule
  Uniform sampling        & 91.338 / 80.236 & 91.445 / 80.318 & 91.430 / 80.280 & 91.444 / 80.301 & 91.436 / 80.295 \\
  Farthest-point sampling & 91.177 / 79.922 & 91.446 / 80.392 & 91.430 / 80.252 & 91.437 / 80.296 & 91.446 / 80.290 \\
  Fixed anchor            & 91.365 / 80.273 & 91.418 / 80.300 & 91.416 / 80.280 & 91.444 / 80.318 & 91.444 / 80.304 \\
  Population greedy       & 91.220 / 79.621 & 91.302 / 79.978 & 91.338 / 80.127 & 91.367 / 80.232 & 91.339 / 80.223 \\
  DIME                    & 91.282 / 79.876 & 91.270 / 79.840 & 91.284 / 79.875 & 91.295 / 79.897 & 91.325 / 79.944 \\
  SEFA                    & 91.302 / 80.249 & 91.334 / 80.317 & 91.348 / 80.199 & 91.427 / 80.288 & 91.449 / 80.357 \\
  RGB anchor              & 91.290 / 80.209 & 91.401 / 80.216 & 91.396 / 80.203 & 91.442 / 80.325 & 91.434 / 80.290 \\
  AdaHSS                  & 91.282 / 79.892 & 91.401 / 80.177 & 91.424 / 80.259 & 91.441 / 80.311 & 91.467 / 80.310 \\
  \bottomrule
\end{tabular}

\end{table*}

\begin{table*}[t]
  \centering\small
  \caption{\textbf{Paired policy comparisons.} Differences are first method minus second
    method, in area points (positive favors the first), with 95\% intervals.
  Shuffled anchors are averaged within each scene before resampling.}
  \label{tab:policy_intervals}
  
\begin{tabular}{llrr}
  \toprule
  Dataset     & Comparison                                & $\Delta$ S-area [95\% CI] & $\Delta$ IoU-area [95\% CI] \\
  \midrule
  HyperCOD    & AdaHSS $-$ Uniform sampling               & +0.649 [+0.277, +1.072] & +0.763 [+0.219, +1.359] \\
              & AdaHSS $-$ Population greedy              & +0.324 [+0.054, +0.641] & +0.466 [+0.036, +0.934] \\
              & AdaHSS $-$ RGB anchor                     & +0.310 [+0.019, +0.645] & +0.219 [-0.212, +0.683] \\
              & RGB anchor $-$ Fixed anchor               & +0.245 [+0.033, +0.455] & +0.551 [+0.229, +0.914] \\
              & RGB anchor $-$ Shuffled anchors           & +0.222 [+0.086, +0.380] & +0.395 [+0.200, +0.604] \\
              & AdaHSS $-$ RGB/history only               & +0.508 [+0.188, +0.890] & +0.784 [+0.335, +1.289] \\
              & AdaHSS $-$ Map-only                       & +0.332 [+0.100, +0.625] & +0.540 [+0.143, +1.000] \\
              & AdaHSS $-$ Image-only                     & +0.481 [+0.182, +0.842] & +0.645 [+0.159, +1.198] \\
              & Map-only $-$ RGB/history only             & +0.175 [-0.109, +0.475] & +0.244 [-0.232, +0.723] \\
              & Image-only $-$ RGB/history only           & +0.027 [-0.216, +0.321] & +0.139 [-0.327, +0.680] \\
              & Image-only $-$ Uniform sampling           & +0.168 [-0.215, +0.546] & +0.118 [-0.497, +0.756] \\
              & AdaHSS $-$ Pooled candidate head          & +0.617 [+0.293, +1.037] & +0.948 [+0.403, +1.548] \\
              & AdaHSS $-$ Deep evidence encoder          & +0.310 [+0.039, +0.643] & +0.395 [-0.096, +0.951] \\
              & AdaHSS $-$ Compact policy                 & +0.234 [-0.021, +0.559] & +0.361 [-0.053, +0.833] \\
              & AdaHSS $-$ Size-balanced state sampling   & +0.290 [+0.017, +0.612] & +0.325 [-0.045, +0.717] \\
              & AdaHSS $-$ Predictor features as evidence & +0.408 [+0.146, +0.707] & +0.726 [+0.295, +1.205] \\
  \midrule
  HSOD-BIT-V2 & AdaHSS $-$ Uniform sampling               & +0.015 [-0.137, +0.142] & +0.020 [-0.253, +0.267] \\
              & RGB anchor $-$ Uniform sampling           & +0.004 [-0.047, +0.045] & +0.021 [-0.094, +0.122] \\
              & AdaHSS $-$ RGB anchor                     & +0.011 [-0.112, +0.108] & -0.002 [-0.206, +0.181] \\
  \bottomrule
\end{tabular}

\end{table*}

\begin{table*}[t]
  \centering\small
  \caption{\textbf{Paired predictor comparisons on HyperCOD.} Differences in S-measure
  and IoU points with 95\% intervals.}
  \label{tab:predictor_intervals}
  
\begin{tabular}{lrrr}
  \toprule
  Comparison                         & $K$ & $\Delta$ S [95\% CI]    & $\Delta$ IoU [95\% CI] \\
  \midrule
  No 5th channel $-$ Shallow encoder & 16  & +0.405 [-0.053, +0.890] & +0.975 [+0.272, +1.695] \\
                                     & 200 & +0.335 [-0.122, +0.807] & +0.806 [+0.121, +1.488] \\
  AdaHSS $-$ Shallow encoder         & 16  & +0.573 [-0.051, +1.203] & +1.820 [+0.833, +2.804] \\
                                     & 200 & +0.529 [-0.129, +1.180] & +1.695 [+0.701, +2.674] \\
  AdaHSS $-$ Duplicate channel       & 2   & +0.484 [-0.004, +1.000] & +1.032 [+0.238, +1.866] \\
                                     & 16  & -0.038 [-0.745, +0.621] & +0.497 [-0.631, +1.612] \\
                                     & 200 & -0.132 [-0.884, +0.567] & +0.404 [-0.739, +1.528] \\
  AdaHSS $-$ Mean pooling            & 16  & +0.761 [+0.395, +1.163] & +1.556 [+0.825, +2.362] \\
                                     & 200 & +0.820 [+0.384, +1.282] & +1.773 [+0.954, +2.630] \\
  AdaHSS $-$ Final-stage fusion      & 16  & +0.325 [-0.127, +0.828] & +0.722 [-0.063, +1.508] \\
                                     & 200 & +0.163 [-0.331, +0.649] & +0.492 [-0.376, +1.345] \\
  \bottomrule
\end{tabular}

\end{table*}

\begin{table}[t]
  \centering\small
  \caption{\textbf{Acquisition computation.} Decision and total time in ms on one A100
  for 16 acquisitions, averaged over 12 scenes, excluding exposure.}
  \label{tab:timing}
  \setlength{\tabcolsep}{2.5pt}
  \resizebox{\linewidth}{!}{
\begin{tabular}{lrrrr}
  \toprule
                          & \multicolumn{2}{c}{HyperCOD} & \multicolumn{2}{c}{HSOD-BIT-V2} \\
  \cmidrule(lr){2-3}\cmidrule(lr){4-5}
  Method                  & Decision                     & Total   & Decision & Total \\
  \midrule
  Uniform sampling        & 0.09                         & 285.46  & 0.12     & 341.79 \\
  Farthest-point sampling & 0.09                         & 286.97  & 0.12     & 337.30 \\
  Fixed anchor            & 0.09                         & 284.89  & 0.12     & 336.67 \\
  Population greedy       & 0.09                         & 286.33  & 0.12     & 338.09 \\
  DIME                    & 97.15                        & 481.85  & 142.02   & 585.01 \\
  SEFA                    & 3203.65                      & 3548.99 & 3275.66  & 3680.75 \\
  RGB anchor              & 6.02                         & 312.15  & 7.99     & 366.85 \\
  AdaHSS                  & 96.80                        & 479.28  & 140.20   & 586.19 \\
  \bottomrule
\end{tabular}
}
\end{table}

On HSOD-BIT-V2, all rules in \cref{tab:fixed_budgets} lie within 0.2 S-measure points and
0.7 IoU points at every budget, and AdaHSS is below uniform sampling at $K=2$.
\Cref{tab:policy_intervals,tab:predictor_intervals} and \cref{tab:encoder_extended}(b) give
the paired intervals cited in the main paper and in this supplement.

\subsection{Computation}
\Cref{tab:timing} measures the computation of each acquisition rule in mixed precision,
after one full-budget warmup.
Decision time sums all selection calls over 16 acquisitions; total time adds RGB
encoding, preprocessing and encoding of acquired images, and decoder updates. Model
loading, data reads and physical exposure are excluded. One AdaHSS decision takes about
6\,ms on HyperCOD and 9\,ms on HSOD-BIT-V2, and a full 16-step rollout stays below
0.6\,s. DIME uses the same network and costs the same; SEFA's gradient-based selection
takes over 3\,s. The RGB anchor makes a single learned decision for all budgets.

\subsection{First crossings and absolute quality}
For scene $i$, let $R_{i}$ and $F_{i}$ be its RGB-only and full-spectrum IoU and $q_{i}(k)$ the
policy's IoU after $k$ acquisitions, all in points. For $F_{i}>R_{i}$ and a fraction
$\alpha\in\{0.75,0.9\}$, define the target and its shortfall at $K=16$ as
\begin{equation}
 \tau_{i}^\alpha=R_{i}+\alpha(F_{i}-R_{i}),\quad
 \delta_{i}=\max\{0,\tau_{i}^{0.9}-q_{i}(16)\}.
\end{equation}
A late first crossing of $\tau_{i}^{0.9}$ can mean either a small distance to a stringent
target or a real segmentation gap; \cref{fig:failure_analysis} separates the two by
pairing the first crossing budget with $\delta_{i}$. The positive-gain scenes number 60 on
HyperCOD and 61 on HSOD-BIT-V2; of these, 6 and 14 first reach the 90\% target after 32
acquisitions.

HyperCOD scene 168 reaches the 75\% target at $K=6$ but the 90\% target only at $K=198$,
with a $K=16$ shortfall of 2.321 points. HSOD-BIT-V2 scene 161 first crosses at $K=181$,
yet its full-spectrum gain is 0.057 points and its $K=16$ shortfall 0.049. Scene 523 is a
real failure: its $K=16$ shortfall is 8.326 points and uniform sampling exceeds AdaHSS by
7.741 points at that budget. Fixed-budget quality and quality--budget area therefore
complement first-crossing statistics.

The cumulative attainment curves in the main paper count scenes that have \emph{ever}
reached the target by each budget; quality need not stay above the target afterward.
Scenes that reach the 90\% target within 32 acquisitions are evaluated up to $K=32$; the
remaining positive-gain scenes continue until their first crossing. The curves therefore
extend to 200 without a complete 200-step trajectory for every scene, whereas the
band-timing analysis in \cref{app:first_appearance} uses the first 32 acquisitions of
every scene. These continuations extrapolate beyond the at most 32 acquisitions of the
policy's training states.

\begin{table*}[t]
\centering\small
\caption{\textbf{Training recipes.} All models train on the full training split with seed 2026 and are evaluated at their final update. States and objectives are described in \cref{app:training}.}
\label{tab:training_recipes}
\resizebox{\textwidth}{!}{\begin{tabular}{lcccc}
\toprule
Setting & Predictor & AdaHSS policy & DIME & SEFA \\
\midrule
Optimizer & AdamW & AdamW & AdamW & AdamW \\
Batch & 12 scenes & 64 states & 32 trajectories & 32 states \\
Initial learning rate & $2\!\times\!10^{-4}$ & $3\!\times\!10^{-4}$ & $3\!\times\!10^{-4}$ & $5\!\times\!10^{-4}$ \\
Weight decay & $5\!\times\!10^{-4}$ & $10^{-2}$ & $10^{-2}$ & $10^{-2}$ \\
Warmup (updates) & 0 & 1,000 & 100 & 500 \\
Schedule & cosine / epoch & cosine / update & cosine / update & cosine / update \\
Endpoint & 150 epochs & 64,000 updates & 1,500 updates & 20,000 updates \\
Objective & weighted BCE + soft IoU & Huber on S-gain & MSE on BCE reduction & mixture NLL + KL \\
State source & random subsets & stored prefix states & $\epsilon$-greedy rollouts & random subsets \\
Frozen modules & RGB model & predictor, RGB encoder & predictor, RGB encoder & predictor, RGB encoder \\
\bottomrule
\end{tabular}
}
\end{table*}
\begin{table*}[t]
\centering\small
\caption{\textbf{Gaussian-setting acquisition on HyperCOD.} (a) Fixed-budget S-measure / IoU in points. (b) Paired IoU differences with 95\% intervals; IoU-area covers $K\le16$.}
\label{tab:encoder_extended}
\textbf{(a) Acquisition quality}\\[3pt]
\begin{tabular}{lrrrrr}
\toprule
Method & $K=2$ & $K=4$ & $K=8$ & $K=16$ & $K=32$\\
\midrule
Uniform sampling & 85.190 / 63.689 & 86.291 / 66.380 & 87.039 / 67.731 & 87.101 / 67.819 & 87.148 / 67.979 \\
Farthest-point sampling & 84.735 / 63.279 & 85.555 / 64.869 & 86.552 / 66.908 & 87.040 / 67.740 & 87.154 / 68.016 \\
RGB anchor & 86.165 / 65.641 & 86.422 / 66.782 & 87.004 / 67.629 & 87.098 / 67.850 & 87.148 / 67.974 \\
AdaHSS & 86.642 / 66.274 & 86.737 / 66.923 & 86.772 / 67.005 & 86.973 / 67.696 & 87.107 / 68.075 \\
\bottomrule
\end{tabular}\\[7pt]
\textbf{(b) Paired differences}\\[3pt]
\begin{tabular}{lrr}
\toprule
Comparison & IoU at $K=2$ [95\% CI] & IoU-area [95\% CI]\\
\midrule
AdaHSS $-$ Uniform sampling & +2.585 [+1.130, +4.221] & +0.373 [-0.114, +0.882] \\
AdaHSS $-$ Farthest-point sampling & +2.995 [+1.497, +4.602] & +0.727 [+0.158, +1.318] \\
AdaHSS $-$ RGB anchor & +0.633 [-0.226, +1.500] & -0.066 [-0.456, +0.347] \\
\bottomrule
\end{tabular}
\end{table*}

\section{Gaussian Tunable-Filter Measurements}
\label{app:encoder}
\begin{figure*}[!t]
\centering
\includegraphics[width=\textwidth]{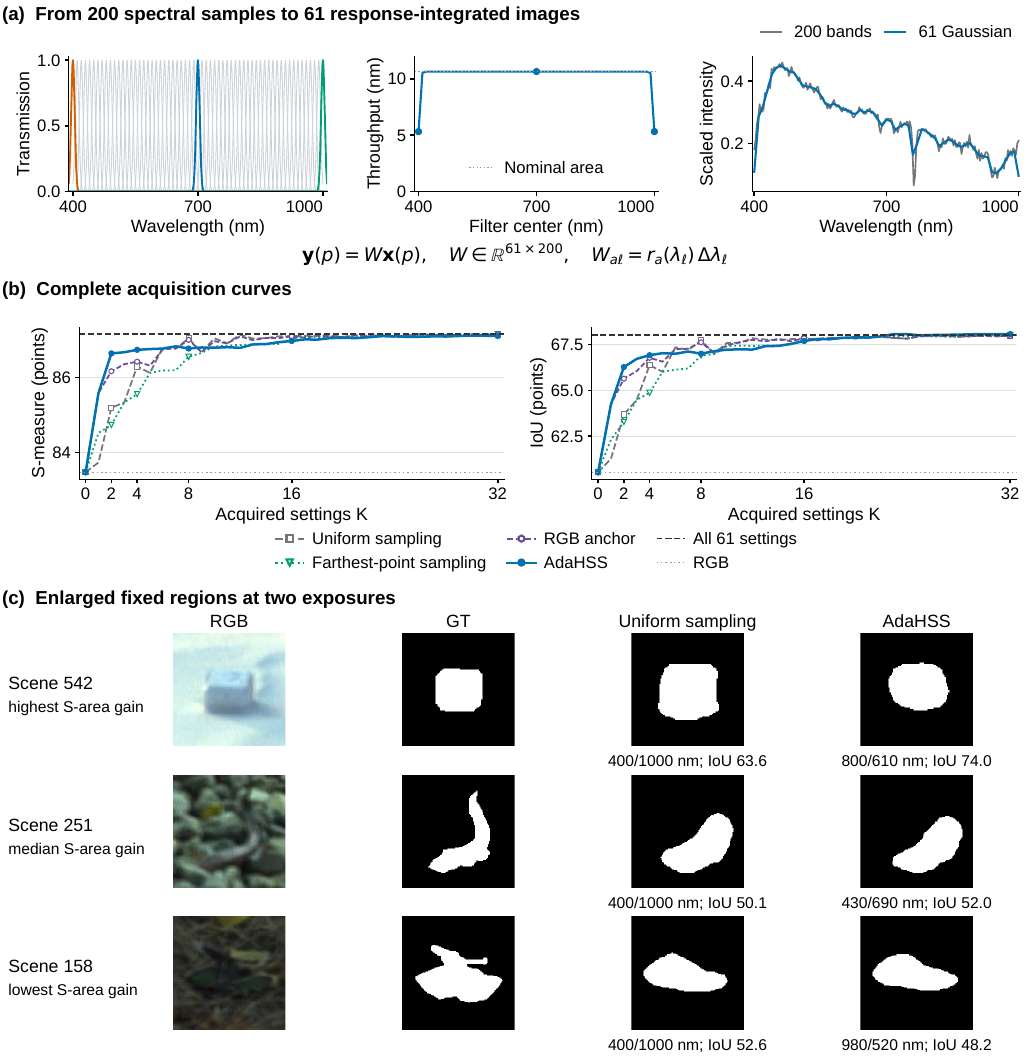}
\caption{\textbf{Gaussian-response integration and adaptive acquisition.}
(a) The 61 responses have peak one, 10\,nm full width at half maximum (FWHM) and 10\,nm center spacing; the
responses at 400, 700 and 1000\,nm are highlighted, and the dotted line marks the nominal Gaussian area. The right panel compares the 200 narrowband
samples (gray) and the 61 Gaussian measurements (blue) of one pixel in scene 542, each
divided by its global scale. (b) Mean curves over the 70 HyperCOD test scenes, including
$K=0$. (c) Enlarged regions of the scenes with the highest, median and lowest paired
S-area gain over uniform sampling, with two exposures for both rules. Regions and the
$90^\circ$ clockwise rotation match main Fig.~4; printed IoUs score the full images, not
the crops.}
\label{fig:encoder_extended}
\end{figure*}

\paragraph{Response integration.}
A tunable filter records a response-weighted integral of the spectrum rather than a
single stored band~\citep{gat2000tunable}. The simulation uses 61 centers
$\mu_{a}=400+10a$\,nm, $a=0,\ldots,60$, and responses
\begin{equation}
 r_{a}(\lambda)=\exp\left[-4\ln 2\left(\frac{\lambda-\mu_{a}}{10\,\mathrm{nm}}\right)^2\right].
\end{equation}
For the 200 source wavelengths $\lambda_{\ell}$ evenly spaced from 400 to 1000\,nm,
$W_{a\ell}=r_{a}(\lambda_{\ell})\Delta\lambda_{\ell}$ uses trapezoidal quadrature:
interior weights are the spectral spacing and the two endpoint weights are half the
spacing. Each pixel $p$ gives $y(p)=Wx(p)$. A setting centered away
from the boundaries integrates about 10.645\,nm of throughput, and the 400 and 1000\,nm
settings integrate 5.322\,nm. All settings share one exposure and one intensity scale,
the 99.5th percentile of the narrowband training cubes times the nominal Gaussian area,
so these throughput differences remain in the measurements.

\paragraph{Residuals and training.}
Let $Z_{I}$ stack RGB values and a constant column over the valid pixels and let
$\mathcal R_{I}=\operatorname{Id}-Z_{I}(Z_{I}^\top Z_{I})^{-1}Z_{I}^\top$ be its least-squares residual
operator. For spatially uniform responses, linearity gives
\begin{equation}
 \mathcal R_{I}\!\left(\sum_{\ell} W_{a\ell}x_{\ell}\right)
 =\sum_{\ell} W_{a\ell}\mathcal R_{I}(x_{\ell}).
\end{equation}
The residual of a filtered image is therefore the same filtered combination of the
per-band residuals, and it is computed from RGB and that image alone. The
Gaussian-setting predictor is trained as in \cref{app:training} on all 280 HyperCOD
training scenes for 150 epochs, with large sets drawn from 17 to 61 settings. New training
states are labeled with this predictor, and its policy trains for 64,000 updates.

\paragraph{Results across budgets.}
With all 61 settings, the predictor reaches 87.161 S-measure, 93.602 mean E-measure,
68.014 IoU, 67.099 adaptive F and 0.00165 MAE. The $K=2$ gain over uniform sampling of
main Sec.~4.5 has interval [1.130, 4.221] (\cref{tab:encoder_extended}). From $K=8$ to 16
AdaHSS falls below uniform sampling (67.005 against 67.731 IoU at $K=8$), so its IoU-area
advantage is 0.373 [$-0.114$, 0.882] and its difference from the RGB anchor $-0.066$
[$-0.456$, 0.347]. With Gaussian settings, the policy's benefit is therefore concentrated
at two to four exposures. In scene 158 (\cref{fig:encoder_extended}(c)), AdaHSS's two
settings give a lower IoU than the uniform pair.

\section{Feedback Inputs, Measurement Stress and Latency}
\label{app:stress}
All experiments in this section use HyperCOD test scenes and the frozen narrowband
predictor and policy of the main paper unless a change is stated.

\begin{table*}[t]
  \centering\small
  \caption{\textbf{Policy feedback inputs on HyperCOD.} Maps and Images list the
    probability maps and acquired images the policy sees; removed inputs are zeroed in
    training and deployment. All policies share the predictor, label protocol and 64,000
  updates. Scores are points with the common AdaHSS predictor.}
  \label{tab:feedback_inputs}
  \setlength{\tabcolsep}{5pt}
  \begin{tabular}{lcc rr rrrrr}
  \toprule
  Policy           & Maps                & Images     & S-area & IoU-area & IoU@2  & IoU@4  & IoU@8  & IoU@16 & IoU@32 \\
  \midrule
  Uniform sampling & --                  & --         & 86.697 & 66.983   & 64.865 & 67.029 & 68.160 & 68.507 & 68.661 \\
  RGB/history only & $p_{0}$               & --         & 86.839 & 66.961   & 65.041 & 66.675 & 67.772 & 68.197 & 68.447 \\
  Map-only         & $p_{0},p_{A}$           & --         & 87.014 & 67.205   & 66.206 & 67.213 & 67.667 & 68.237 & 68.456 \\
  Image-only       & none                & \checkmark & 86.865 & 67.100   & 65.376 & 66.725 & 67.787 & 68.492 & 68.758 \\
  AdaHSS           & $p_{0},p_{A}$           & \checkmark & 87.346 & 67.746   & 66.913 & 67.779 & 68.253 & 68.594 & 68.791 \\
  \bottomrule
\end{tabular}

\end{table*}

\begin{table*}[t]
  \centering\small
  \caption{\textbf{Test-time measurement perturbations on HyperCOD.} IoU-area and full-200
    IoU in points, retained gain, and paired IoU-area differences with 95\% intervals.
    Shift is in model-grid pixels (about 3.7 native pixels); Combined uses 1\,px,
    $\gamma=0.1$ and 30\,dB.}
  \label{tab:stress}
  \resizebox{\textwidth}{!}{\begin{tabular}{lrrrrrrrll}
  \toprule
            & \multicolumn{4}{c}{IoU-area} & Full-200 & \multicolumn{2}{c}{Retained} & \multicolumn{2}{c}{AdaHSS $-$} \\
  \cmidrule(lr){2-5}\cmidrule(lr){7-8}\cmidrule(lr){9-10}
  Condition & AdaHSS & RGB anchor & Pop.\ greedy & Uniform & IoU & AdaHSS & Uniform & Uniform sampling & Population greedy \\
  \midrule
  Clean                 & 67.746 & 67.527 & 67.280 & 66.983 & 68.745 & 1.00 & 1.00 & +0.763 [+0.219, +1.359] & +0.466 [+0.036, +0.934] \\
  Noise, 40\,dB         & 67.714 & 67.515 & 67.281 & 66.976 & 68.744 & 1.00 & 1.00 & +0.738 [+0.195, +1.336] & +0.433 [-0.011, +0.909] \\
  Noise, 30\,dB         & 67.587 & 67.476 & 67.135 & 66.945 & 68.712 & 0.98 & 0.99 & +0.642 [+0.081, +1.248] & +0.452 [+0.000, +0.931] \\
  Noise, 20\,dB         & 67.051 & 67.009 & 66.719 & 66.560 & 68.326 & 0.90 & 0.93 & +0.491 [-0.126, +1.142] & +0.332 [-0.119, +0.832] \\
  Shift, 0.5\,px        & 66.984 & 66.942 & 66.580 & 66.406 & 68.095 & 0.89 & 0.91 & +0.578 [+0.055, +1.143] & +0.404 [-0.086, +0.884] \\
  Shift, 1\,px          & 65.536 & 65.497 & 65.431 & 65.165 & 67.224 & 0.69 & 0.72 & +0.371 [-0.336, +1.047] & +0.105 [-0.516, +0.671] \\
  Shift, 2\,px          & 63.403 & 63.295 & 62.481 & 62.792 & 64.765 & 0.40 & 0.35 & +0.611 [-0.106, +1.382] & +0.922 [+0.110, +1.867] \\
  Gain, $\gamma=0.05$   & 67.750 & 67.520 & 67.263 & 66.973 & 68.765 & 1.00 & 1.00 & +0.778 [+0.241, +1.375] & +0.487 [+0.025, +0.980] \\
  Gain, $\gamma=0.1$    & 67.765 & 67.574 & 67.235 & 67.026 & 68.805 & 1.00 & 1.01 & +0.739 [+0.124, +1.383] & +0.531 [+0.087, +1.015] \\
  Gain, $\gamma=0.2$    & 67.752 & 67.419 & 67.133 & 66.960 & 68.765 & 1.00 & 1.00 & +0.791 [+0.157, +1.482] & +0.618 [+0.097, +1.163] \\
  Combined              & 65.736 & 65.609 & 65.297 & 65.209 & 67.198 & 0.72 & 0.72 & +0.528 [-0.113, +1.188] & +0.439 [-0.129, +1.049] \\
  \bottomrule
\end{tabular}
}
\end{table*}

\paragraph{Feedback inputs.}
The policy variants are defined in \cref{app:policy_analysis}. Neither input alone
recovers the full policy (\cref{tab:feedback_inputs,tab:policy_intervals}): map-only and
image-only are 0.540 [0.143, 1.000] and 0.645 [0.159, 1.198] IoU-area below AdaHSS. The
image-only gap is $-1.537$ [$-2.429$, $-0.701$] IoU at $K=2$ and $-0.102$ [$-0.603$, 0.322] at
$K=16$, and image-only trails map-only by 0.830 [0.127, 1.587] IoU at $K=2$, so the maps
matter most for the first choices. Image-only removes both the RGB-only and the current
map, so this comparison does not separate the two.

\paragraph{Predictor-free acquisition.}
The image-only policy never reads a prediction, so acquisition runs without the predictor
and one segmentation decode follows the last capture. End-to-end rollouts on one A100,
averaged over 12 test scenes after a warm-up scene and excluding exposure and data reads,
take 0.215, 0.486 and 0.851\,s for AdaHSS and 0.190, 0.370 and 0.613\,s for image-only at
$K=4$, 16 and 32 (a separate run from \cref{tab:timing}), a reduction of 11.3--27.9\%.
Its IoU-area is only 0.118 [$-0.497$, 0.756] above uniform sampling, so it does not
establish an acquisition advantage over that control.

\paragraph{Measurement perturbations.}
To test sensitivity to the idealized sensor, each acquired band image $x_{b}$ on the
$336\times455$ content grid is perturbed at test time as
\begin{equation}
  \begin{split}
    \tilde x_{b}&=\mathcal T_{r,\theta_{b}}(x_{b})\,e^{\gamma z_{b}}+\sigma_{b}\varepsilon_{b},\\
    \sigma_{b}&=10^{-\mathrm{SNR}/20}\operatorname{mean}_{p}\big|\mathcal
    T_{r,\theta_{b}}(x_{b})(p)\big|\,e^{\gamma z_{b}}.
  \end{split}
  \label{eq:stress}
\end{equation}
Here $\mathcal T_{r,\theta_{b}}$ translates the image by $r$ model-grid pixels in direction
$\theta_{b}\sim U[0,2\pi)$ with bilinear interpolation and border padding, $z_{b}\sim
\mathcal N(0,1)$ sets a per-band exposure gain with log-standard deviation $\gamma$, and
$\varepsilon_{b}$ is i.i.d.\ standard Gaussian pixel noise whose scale $\sigma_{b}$ gives the
stated signal-to-noise ratio (SNR), defined here as the amplitude ratio in decibels of the mean absolute noiseless
image intensity to the pixel-noise standard deviation. The RGB image is unperturbed, and the residual $e_{a}$ is refitted on $\tilde
x_{b}$. Draws are fixed per condition and scene, so every rule sees the same image of a
given band. The AdaHSS policy observes the perturbed images; no model is retrained. The
retained gain of a rule in condition $c$ is $(\mathrm{IoU\text{-}area}_{c}-q_{0})/
(\mathrm{IoU\text{-}area}_{\mathrm{clean}}-q_{0})$ with $q_{0}=60.535$ the RGB-only IoU.

\Cref{tab:stress} shows that exposure-gain errors up to $\gamma=0.2$ and noise down to
30\,dB retain at least 98\% of the gain, and 20\,dB retains 90\%. Misregistration is the
main sensitivity: 0.5, 1 and 2 model pixels retain 89\%, 69\% and 40\%. The full-200 IoU
drops by 3.98 points at 2\,px, so the loss comes mainly from the predictor reading
misaligned evidence; uniform sampling retains similar fractions. The spectral gain over RGB
stays positive in every condition, narrowest at 2\,px with $+2.868$ [1.269, 4.676]
IoU-area. AdaHSS stays above uniform sampling and population greedy in every condition;
its interval over uniform sampling excludes zero for clean inputs, all gain errors, 40 and
30\,dB noise and 0.5\,px shift.

\end{document}